\documentclass{article} %

\usepackage{iclr2027_conference,times}

\usepackage{hyperref}
\usepackage{url}

\usepackage{graphicx}
\usepackage{tikz}
\usepackage{multirow}
\usepackage{comment}

\usepackage{booktabs}
\usepackage{adjustbox}
\usepackage{bm}
\usepackage{color}
\usepackage{xcolor}
\usepackage{fancyvrb}
\usepackage{algorithm,algpseudocode}
\algrenewcommand\algorithmicrequire{\textbf{Input:}}
\algrenewcommand\algorithmicensure{\textbf{Output:}}
\usepackage{mathrsfs}
\usepackage{makecell}
\usepackage{wrapfig}
\usepackage{enumitem}
\usepackage{subcaption}
\usepackage{dsfont}

\usepackage{amsmath,amsfonts,bm,mathtools}
\usepackage{cleveref}
\usepackage[table]{xcolor}

\usepackage{xspace}
\newcommand{\our}{ParaNO\xspace}
\newcommand{\ourbench}{NL6\xspace}

\title{Paradifferential Neural Operators: \\ Better Call Bony for Non-Linear PDEs}

\newcommand{\samethanks}[1][\value{footnote}]{\footnotemark[#1]}

\author{Daniel Sanchez \; Tolga Birdal \; Stefanos Zafeiriou \; Simone Foti\stepcounter{footnote}\thanks{Joint senior authors, equal contribution. 
Correspondence to: \texttt{\scriptsize s.foti@imperial.ac.uk}.
} \\
Imperial College London, Department of Computing
\And Massimiliano Esposito\samethanks  \\
Axiom Math
}

\definecolor{cOrange}{rgb}{1, 0.9, 0.8}
\definecolor{cBlue}{rgb}{0.9, 0.9, 1}
\definecolor{cPink}{rgb}{0.95, 0.9, 0.95}
\newcommand{\colorbadge}[2]{{\setlength{\fboxsep}{1.5pt}\colorbox{#1}{#2}}}

\def\eqref#1{equation~\ref{#1}}

\def\1{\bm{1}}

\def\mA{{\bm{A}}}

\def\mK{{\bm{K}}}

\def\mQ{{\bm{Q}}}

\def\mU{{\bm{U}}}
\def\mV{{\bm{V}}}
\def\mW{{\bm{W}}}
\def\mX{{\bm{X}}}
\def\mY{{\bm{Y}}}

\DeclareMathAlphabet{\mathsfit}{\encodingdefault}{\sfdefault}{m}{sl}
\SetMathAlphabet{\mathsfit}{bold}{\encodingdefault}{\sfdefault}{bx}{n}

\newcommand{\Fo}{\mathcal{F}} %

\crefname{section}{Sec.}{Secs.}
\Crefname{section}{Sec.}{Secs.}
\crefname{equation}{Eq.}{Eqs.}
\Crefname{equation}{Eq.}{Eqs.}
\crefname{figure}{Fig.}{Figs.}
\Crefname{figure}{Fig.}{Figs.}
\crefname{table}{Tab.}{Tabs.}
\Crefname{table}{Tab.}{Tabs.}
\crefname{thm}{Thm.}{Thms.}
\Crefname{thm}{Thm.}{Thms.}
\crefname{conj}{Conj.}{Conjs.}
\Crefname{conj}{Conj.}{Conjs.}
\crefname{dfn}{Dfn.}{Dfns.}
\crefname{dfn}{Dfn.}{Dfns.}
\crefname{remark}{remark}{remarks}
\Crefname{Remark}{Remark}{Remarks}
\crefname{prop}{Prop.}{Prop.}
\Crefname{prop}{Prop.}{Prop.}
\Crefname{algorithm}{Alg.}{Alg.}
\crefname{appendix}{App.}{Apps.}
\Crefname{appendix}{App.}{Apps.}
\crefname{appsec}{appendix}{appendices}
\Crefname{appsec}{Appendix}{Appendix}

\definecolor{cobalt}{HTML}{4c80a0}    
\definecolor{sage}{HTML}{5FA8A3}   
\definecolor{terracotta}{HTML}{B86B54} 
\definecolor{mygreen}{HTML}{30c348}
\definecolor{mypink}{HTML}{e45982}
\definecolor{myblue}{HTML}{3151af}

\newcommand{\coloredUnderbrace}[3]{%
  \begingroup
  \color{#1}%
  \underbrace{\normalcolor #2}_{#3}%
  \endgroup
}

\renewcommand{\paragraph}[1]{{\vspace{0.3mm}\noindent \bf #1}.}

\newcommand{\iu}{\mathrm{i}}

\newcommand{\sota}{SotA\xspace}

\iclrarxivcopy

\begin{document}
    \maketitle
    
    \begin{abstract}
    Neural Operators have emerged as powerful architectures for learning mappings between infinite-dimensional function spaces. While predominantly deployed as PDE surrogates, their broader promise in data-driven AI for Science requires models capable of rigorously resolving complex non-linear interactions.
    To address this, we introduce \our, a Fourier-based neural operator grounded in paradifferential calculus. Crucially, \our leverages Bony's decomposition to efficiently learn the cross-scale frequency interactions caused by non-linearities.
    Alongside our method, we introduce The Non-Linear Six (The \ourbench), a curated benchmark designed to systematically isolate distinct classes of algebraic non-linearities without geometric confounding. \our improves over \sota\ baselines by $23\%$ on Navier--Stokes, by $13\%$ and $22\%$ on two benchmarks from The Well, and reduces errors by factors of $1.6\times$ to $3.7\times$ on five of the six PDEs in the \ourbench. 
    Project page at \href{https://circle-group.github.io/research/ParaNO}{circle-group.github.io/research/ParaNO}.   
\end{abstract}

    \section{Introduction}
    \label{sec:intro}

    \begin{wrapfigure}[14]{R}[0pt]{0.4\linewidth}
        \centering
        \vspace{-12pt}
        \includegraphics[width=\linewidth]{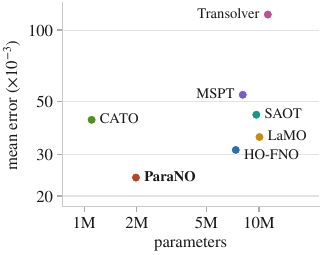}
        \vspace{-19pt}
        \caption{ $\ell^2$ error against model size on Navier--Stokes.}
        \label{fig:ns-params}
    \end{wrapfigure}
    Humans strive to understand, model, and interpret the world. For centuries, %
    Partial Differential Equations (PDEs) have served as the foundational language for modelling continuous systems~\citep{cajori1928early} across most scientific and engineering disciplines. For instance, they describe complex fluid phenomena such as turbulence and weather patterns, while also governing fundamental processes within electrodynamics, solid and quantum mechanics, chemistry, and robotics.
    Even when the underlying equations are known, most PDEs lack closed-form solutions and must be resolved through computationally expensive numerical approximations, which slow down scientific discovery. Neural Operators (NOs)~\cite{kovachki2023neural} have recently emerged as an efficient alternative for learning directly from data at arbitrary resolutions, as well as in complex systems where physical laws are unknown and initial conditions are scarce. 
    They learn mappings between functions on continuous domains and generalise standard network layers by applying an integral operator with a learnable continuous kernel across the physical domain~\citep{azizzadenesheli2024neural}. While several methods operate directly in the physical domain~\citep{li2021fourier, tiwari2025latent, curvo2026mspt, cheng2026cato}, popular alternatives carry out the integration in Fourier space via spectral multiplication~\citep{li2021fourier, tran2023factorized, colagrande2026higher, zhou2026saot}. 

    In this work, we propose the \textbf{Paradifferential Neural Operator} (\our), a novel NO explicitly designed to handle non-linear PDEs in Fourier domain through a theoretical grounding in Bony's \emph{paradifferential calculus}~\citep{bony1981, metivier2008differential}. 
    This framework addresses cross-frequency modulation by recognising that not all scale interactions behave identically.
    It uses Littlewood--Paley decompositions~\citep{bahouri2011fourier} to split a non-linear product into \emph{paraproducts} (where low-frequency components interact with high-frequencies) and a remainder (where comparable frequencies interact). By separating these dominant multi-scale modulations from resonances, the framework effectively linearises the equations. Our \our~translates this principle into deep learning. 
    It employs these decompositions to partition the frequency spectrum into exponentially scaled \emph{dyadic} bands, thereby isolating low--high and high--low frequency modulations from resonant mixing. To ensure computational tractability, each dyadic band is parametrised with a different learnable kernel using a low-rank separable factorisation. 
    
    While \our applies to arbitrary PDEs, its structural priors are conceived for systems where spectral energy actively couples, cascades, or propagates across scales (e.g., atmospheric dynamics, turbulent fluid cascades, and acoustic scattering). More precisely, we hypothesize that this inductive bias is most useful when such cross-scale interactions remain important in the target input–output map.
    In light of this, we also introduce the Non-Linear Six (the \ourbench) benchmark, a dataset of six PDEs exhibiting non-linear interactions, numerically simulated on periodic grids.
    
    Empirically, \our establishes a new state-of-the-art on the inherently non-linear Navier--Stokes equations from Geo-PDE. As illustrated in \cref{fig:ns-params}, it reduces the error of the best-performing baseline by $23\%$ while operating with significantly fewer parameters than most contemporary models. 
    It also outperforms all evaluated baselines on two benchmarks from The Well, reducing error over the strongest baseline by $13\%$ on Rayleigh--B\'enard and $22\%$ on Shear Flow.
    Furthermore, on \ourbench, \our strictly dominates five out of six tasks. Compared to standard operators, it achieves massive error reductions across the most challenging non-linear regimes, demonstrating that our architectural priors effectively translate to empirical gains.
    
    To summarise, our key contributions are:
    \begin{enumerate}[noitemsep, leftmargin=*, topsep=0.1pt]
        \item \textbf{A Paradifferential Layer (ParaLayer)}, conceived to mimic physical systems by explicitly separating the evaluation of baseline linear dynamics and non-linear interactions.
      \item \textbf{A theoretically motivated approach for learning the paradifferential interactions} emerging in non-linear interactions which is grounded in Bony's decomposition. 
      \item \textbf{A parameter-shared kernel factorisation} that enables highly expressive, band-specific spectral responses while strictly bounding the overall parameter cost.
      \item \textbf{The Non-Linear Six benchmark}, comprising six PDE-related learning tasks on periodic uniform grids. The suite combines temporal prediction with static operator evaluation, covering distinct sources of algebraic non-linear dependence within a common spatial representation.
    \end{enumerate}

    \section{Background}
    \label{sec:bkg}

    \paragraph{Non-linearity in PDEs} A common method to assess the algebraic complexity of a PDE is to assess its linearity. By observing how an unknown function and its derivatives appear, we can distinguish four types of PDEs: linear, semi-linear, quasi-linear and fully non-linear. In linear PDEs, an unknown multivariate function $u(x,t)$ (also represented with $u$ for ease of notation) and its derivatives form a linear combination where the coefficients depend only on the independent variables (e.g., $\partial_t u - t \partial_{xx}u = 0$). In semi-linear PDEs, lower-order terms can be non-linear (e.g., $\partial_t u - t \partial_{xx}u = u^2$). In quasi-linear PDEs, the coefficients of the highest order derivatives can be functions of the unknown or its lower-order derivatives (e.g., $\partial_t u + u\partial_{xx} u = 0$). Finally, as the name suggests, the fully non-linear PDEs have non-linearities also on the highest-order derivatives (e.g., $(\partial_{xx} u)^2 + \partial_t u = 0$). 
 
    To understand the theoretical implications of this classification, we must observe how PDEs behave in Fourier space.
    Consider, for instance, $\partial_t u - \nu \partial_{xx}u = 0$. By rewriting the unknown in terms of its Fourier series, it can be easily shown that taking the spatial Fourier transform of this linear PDE gives $\partial_t \widehat{u}(k) + \nu k^2 \widehat{u}(k) = 0$.
    Here, each frequency $k$ evolves independently: the Fourier coefficients $\widehat{u}(k)$ are simply multiplied by a frequency-dependent factor $\nu k^2$. More generally, any constant-coefficient linear differential operator $\mathcal{D}$ becomes a Fourier multiplier, $\smash{\widehat{\mathcal{D}u}(k) = \lambda(k)\widehat{u}(k)}$, and therefore does not create interactions between different frequencies.
    On the other hand, non-linear PDEs, like the quasi-linear Burgers' equation $\partial_t u + u\,\partial_x u = 0$, exhibit significant frequency interactions. In fact, just by observing its non-linear part $u\,\partial_x u$ in terms of its Fourier series, we have $\smash{u(x, t) = \sum_{k_1} \widehat{u}(k_1)e^{\iu k_1x}}$ and $\smash{\partial_x u(x,t) = \sum_{k_2} \iu k_2\,\widehat{u}(k_2)e^{\iu k_2x}}$. Crucially, when multiplying the two terms,
    the exponentials are combined according to $e^{\iu k_1x}\cdot e^{\iu k_2x} = e^{\iu (k_1 + k_2)x}$. Through Euler's formula ($\smash{e^{\iu\theta} = \cos\theta + \iu\sin\theta}$), it becomes explicit that the combined exponent directly determines spatial oscillations at frequency $k_1 + k_2$. For a low--high frequency interaction, such as $k_1=2$ and $k_2=100$, the new spatial frequency of the exponential ($k_1+k_2=102$) remains very close to the original high frequency $k_2=100$. The interaction has not created a qualitatively different spatial scale and the low-frequency component ($k_1=2$) merely modulates the highly oscillatory one. 
    If we consider two high frequencies, such as $k_1=100$ and $k_2=\pm100$, their product generates $e^{\iu200x}$ and $e^{\iu0x}=1$. The former creates an entirely new and much higher spatial frequency, while the latter resonant interaction produces a constant bias. Neither result can be interpreted as one slowly varying component modulating another. This observation motivates a more structured treatment of spectral interactions in non-linear PDEs.
    \begin{figure}[t]
        \centering
        \includegraphics[width=1\linewidth]{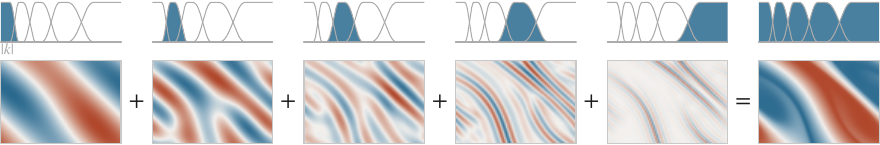}
        \vspace{-18pt}
        \caption{Dyadic Littlewood--Paley decomposition of a 2D scalar field. \textit{Top}: Partition of the frequency domain into dyadic bands. \textit{Bottom}: The corresponding band-pass filtered components $\Delta_j u$ isolating progressively finer spatial scales, which sum to reconstruct the original field (\textit{right}). %
        }
        \label{fig:dyadic_decomp}
    \end{figure}

    \begin{wrapfigure}[12]{R}[0pt]{0.25\linewidth}
        \centering
        \vspace{-10pt}
        \includegraphics[width=\linewidth]{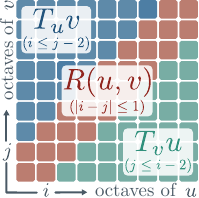}
        \vspace{-16pt}
        \caption{Bony's interacting octaves (\cref{eq:paraproduct}).}
        \label{fig:paraproduct}
    \end{wrapfigure}
    \noindent\textbf{Paradifferential Calculus}.  Rather than treating the full spectral convolution as an unstructured sum of frequency pairs, \emph{paradifferential calculus} organises interactions according to their relative scales~\citep{metivier2008differential}. 
    In particular, a generic function $f$ is Littlewood--Paley decomposed across frequency octaves as $\smash{f = \sum_{n=-\infty}^{+\infty} \Delta_n f}$, where $\smash{\Delta_n f = \mathcal{F}^{-1}[\Phi_n(k)\smash{\widehat{f}}(k)]}$ is a band-pass filtering operation using a smooth bump mask function $\Phi_n$ that becomes progressively wider in frequency space and isolates progressively finer scales (see \cref{fig:dyadic_decomp})~\citep{bahouri2011fourier}. 
    By also introducing a low-pass filter $\smash{S_m f = \sum_{n=-\infty}^{m-1} \Delta_n f}$ computing the sum of all frequency bands $n$ strictly smaller than $m$, it is possible to define the paraproduct as $ T_f g = \sum_m (S_{m-1} f)(\Delta_m g)$. This captures asymmetric interactions between slowly varying low-frequencies of $f$ that act as a local modulating coefficient on the highly oscillatory frequencies of $g$. 
    In non-linear PDEs, we can generically represent interactions between the unknown and/or its derivatives as $uv$. If we index the octaves of $u$ and $v$ with $i$ and $j$ respectively, Bony's decomposition~\citep{bony1981} then organises the product into three non-overlapping regions (\cref{fig:paraproduct}):
    \begin{equation}
        \label{eq:paraproduct}
        uv = 
            \coloredUnderbrace{cobalt}{T_u v}{\text{low--high } (i \le j-2)} + 
            \coloredUnderbrace{sage}{T_v u}{\text{high--low } (j \le i-2)} + 
            \coloredUnderbrace{terracotta}{R(u,v)}{\text{comparable } (|i-j| \le 1)}.    
    \end{equation}
    where $R(u,v) = \sum_{\vert{}i-j\vert{} \le 1} (\Delta_i u)(\Delta_j v)$ is a remainder capturing resonant interactions at comparable scales and generating entirely new macroscopic frequencies.
    
    Neural Operators act as surrogates for an underlying PDE by predicting how an input function is mapped to its future state. However, current Fourier-based neural operators do not make any distinctions between linear and non-linear PDEs. Standard FNOs treat Fourier modes independently in the spectral layers, relying entirely on pointwise spatial activation functions to implicitly mix frequencies. While this implicit coupling is theoretically universal, it is structurally agnostic to the underlying PDE and the true spectral interactions. Conversely, higher-order models (e.g., \cite{gao2025dynamic, colagrande2026higher}) attempt generic dense coupling between all frequency pairs in the spectral domain, which scales poorly and ignores scale locality. By embedding Bony's paraproduct (\cref{eq:paraproduct}) directly in the NO, we introduce an architectural inductive bias that explicitly models frequency interactions and resonant behaviours that characterise the vast majority of governing PDEs.

    \section{Paradifferential Neural Operators (ParaNO)}
    \label{sec:parano}

\begin{figure}[t]
        \centering
        \includegraphics[width=\textwidth]{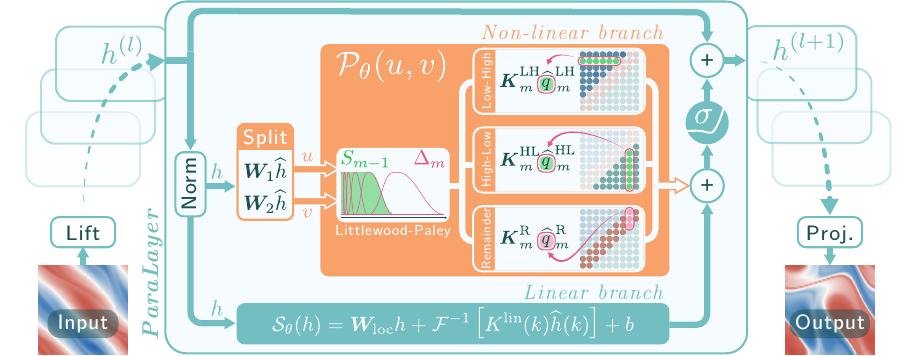}
        \caption{The \our architecture. In each ParaLayer, the latent state $h^{(l)}$ is mapped to $h^{(l+1)}$ by summing a residual skip connection with a linear branch $\mathcal{S}_\theta(h)$ and a non-linear paradifferential branch $\mathcal{P}_\theta(u,v)$. Within $\mathcal{P}_\theta$, the normalised latent state is split into two feature fields $u, v$ via linear spectral projections ($\smash{\mW_1 \widehat{h}, \mW_2 \widehat{h}}$), which undergo Littlewood--Paley decomposition into Low--High, High--Low, and Remainder frequency interactions. The highlighted slices in Bony's interacting octaves (shown for $m=6$) select the frequency pairings $(i,j)$ combining low-pass \textcolor{mygreen}{$S_{m-1}$} and band-pass \textcolor{mypink}{$\Delta_m$} components to form each spatial field $q_m$, which is Fourier-transformed to $\widehat{q}_m$ and channel-mixed with learned spectral kernels  $\boldsymbol{K}_m$.}
        \label{fig:parano-arch}
    \end{figure}

    Our Paradifferential Neural Operator (ParaNO) consists of a pointwise lifting, a sequence of paradifferential layers (ParaLayers), and a final projection onto the solution space (\cref{fig:parano-arch}). In this section, we first develop the core paradifferential branch, its spectral interaction formulation, kernel parametrisation, and latent factor splitting. Then, we outline their integration into the ParaLayer.

    \paragraph{Learning paradifferential interactions}
        At the core of our ParaLayers lies Bony's decomposition introduced in \cref{sec:bkg}: first we let frequency interactions spontaneously emerge within each of the three regimes introduced by the decomposition in \cref{eq:paraproduct}, then we learn how to combine them in the Fourier domain. 
    
        Since terms from each component of \cref{eq:paraproduct} are mixed in Fourier space, it is useful to re-write them in the spectral domain. Using the generic band index $m$ established for the paraproduct definition (\cref{sec:bkg}), we transform the low--high interaction as:
        \begin{equation*}
            \Fo\big[T_u v\big] = \Fo\Big[\sum_m (S_{m-1} u)(\Delta_m v)\Big] = \sum_m\Fo\big[(S_{m-1} u)(\Delta_m v)\big] = \sum_m \widehat{q}_m^{\;\mathrm{LH}}.
        \end{equation*}   
        Just as this isolates the low-high spectral contribution $\widehat{q}_m^{\;\mathrm{LH}} = \Fo[(S_{m-1} u)(\Delta_m v)]$, we similarly obtain the high--low $\widehat{q}_m^{\;\mathrm{HL}} = \Fo[(S_{m-1} v)(\Delta_m u)]$ and remainder $\widehat{q}_m^{\;\mathrm{R}} = \Fo\big[ (\Delta_m u) \sum_{\vert{}n-m\vert{}\le 1} \Delta_n v \big]$, where we also rearrange the double sum to isolate a single outer band index $m$, thus ensuring a unified representation across all three terms.
        It is important to note that, following the product--convolution identity $\smash{\Fo[fg]=\widehat{f}\ast\widehat{g}}$, all the three spectral contributions are effectively convolutions over frequencies of band- and low-pass filtering operations, all applied channel-wise.
    
        By Bony's identity, a direct unweighted sum of these contributions over all dyadic bands $m$ and interaction types $\alpha\in\mathcal{A}=\{\mathrm{LH},\mathrm{HL},\mathrm{R}\}$ exactly reconstructs the Fourier transform of the full physical product, $\Fo[uv]$. Rather than simply rebuilding this rigid product, we define a parametrised paradifferential branch $\mathcal{P}_\theta(u, v)$ that transforms each spectral contribution through a learned kernel before aggregation:
        \begin{equation}
            \label{eq:paradiff-branch}
            \mathcal{P}_\theta(u, v) = \Fo^{-1}\!\left[ \sum_m \sum_{\alpha\in\mathcal{A}} K_m^\alpha(k)\,\widehat{q}_m^{\;\alpha}(k) \right].
        \end{equation}
        This construction deliberately separates the generation of new frequency interactions (handled by the underlying convolutions in $\widehat{q}_m^{\;\alpha}(k)$) from their spectral scaling. By applying a learned spectral kernel $K_m^\alpha(k)$ that mixes channels independently at each output frequency $k$, we grant the network the capacity to scale responses dynamically across the spectrum. Crucially, the kernel's dependence on $m$ and $\alpha$ allows the model to learn distinct, frequency-dependent responses based on both the interaction scale and type, effectively transforming the branch into a highly expressive, learned paradifferential operator.
        
    \paragraph{Kernel parametrisation}
        While \cref{eq:paradiff-branch} is entirely defined in continuous space, to introduce our learned spectral kernels $K_m^\alpha(k)$, it is useful to examine the dimensionality of the discretised counterparts. Let $u(x)$ and $v(x)$ represent continuous latent fields with $C$ channels. Upon discretisation onto a 2D spatial grid of size $N_x \times N_y$, these fields are defined as $\mU, \mV \in \mathbb{R}^{C \times N_x \times N_y}$. 
        Consequently, when transformed to the truncated Fourier domain, the computed spectral contribution $\smash{\widehat{\mQ}_m^{\;\alpha}}$ takes the shape of a $C \times M_x \times M_y$ complex tensor. At any single discrete frequency coordinate $k = (k_x, k_y)$, this object evaluates to a simple 1D complex vector in $\mathbb{C}^C$. To mix information across these features, the corresponding kernel $K_m^\alpha(k)$ must evaluate to a dense complex weight matrix $\mK_m^\alpha[k_x, k_y] \in \mathbb{C}^{C \times C}$. However, instantiating a separate $C \times C$ matrix for every discrete frequency coordinate across all the $J$ frequency bands would impose a prohibitive parameter cost of $\mathcal{O}(J C^2 M_x M_y)$. Therefore, to ensure efficiency, we instead parametrise the discrete spectral kernel using a \textit{free modes} separable tensor factorisation~\citep{kolda2009tensor, kossaifi2024tfno}:
        \begin{equation}
            \label{eq:parano-kernel-factorisation}
            \mK_m^\alpha[k_x,k_y]=\sum_{r=1}^{R}\mX_m^\alpha[r,k_x]\,\mY_m^\alpha[r,k_y]\,\mA[r],
        \end{equation}
        where $\mA \in \mathbb{C}^{R\times C \times C}$ is a shared channel-mixing matrix for all bands in the layer, while the 2D arrays $\mX_m^\alpha \in \mathbb{C}^{R \times M_x}$ and $\mY_m^\alpha \in \mathbb{C}^{R \times M_y}$ define separate, scale-specific discrete frequency profiles for each band $m$. Through this formulation, the scalar weights $\mX_m^\alpha[r,k_x]$ and $\mY_m^\alpha[r,k_y]$ scale the corresponding $C \times C$ matrix slice $\mA[r]$. By sharing the channel transformations across bands while learning independent spatial frequency filters, this scheme reduces the complex-valued parameter complexity for an interaction family from $\mathcal{O}(JR(C^2 + M_x + M_y))$ to $\mathcal{O}(R(C^2 + J(M_x + M_y)))$. This provides the necessary capacity to learn band-dependent pseudo-differential responses without unnecessary redundancy. Alternative parametrisation schemes exploring different capacity trade-offs are detailed and ablated in \cref{app:ablation}.

    \paragraph{Constructing the interacting factors}
        Bony's paralinearisation theorem establishes that smooth local PDE non-linearities can be reduced to sums of paraproducts with potentially non-linear coefficients, up to remainders.
        Classically, the bilinear paraproducts and the remainder operate on explicit physical quantities (e.g., $u, v \in \{f, \partial_x f, \nabla f, \dots\}$). Rather than enforcing predefined physical identities on the latent channels, each layer dynamically learns two linear projections that split the incoming latent field $h$ (with $C$ channels) into optimal bilinear operands $u$ and $v$, allowing successive layers to naturally compose these into higher-order interactions.   
        We construct these factors directly via channel mixing in the Fourier domain:
        \begin{equation}
            \label{eq:parano-factors}
            \widehat{u}(k)=\mW_1\widehat{h}(k),
            \qquad
            \widehat{v}(k)=\mW_2\widehat{h}(k),
            \qquad
            \text{with } \mW_1,\mW_2\in\mathbb{C}^{C\times C}.
        \end{equation}
        Applying this linear complex projection guarantees that $u$ and $v$ perfectly inherit the band-limited spectral support of $h$, ensuring the paradifferential decomposition operates on strictly band-preserved data.

    \paragraph{Paradifferential Layer (ParaLayer)} 
        Having established all the core components required to ground NOs in paradifferential calculus, we now describe how to assemble them in the core building block of \our, the ParaLayer. While Bony's calculus rigorously isolates the non-linear interactions into $\mathcal{P}_\theta(u, v)$, physical systems are fundamentally driven by both non-linear interactions and baseline linear dynamics. To mirror this duality, the paradifferential branch operates in parallel with a linear spectral branch $\mathcal{S}_\theta$, defined as: 
        \begin{equation}
            \label{eq:parano-linear-branch}
            \mathcal{S}_\theta(h) = \mW_\mathrm{loc}h + \Fo^{-1}\left[K^\mathrm{lin}(k)\widehat{h}(k)\right] + b.
        \end{equation}
        This operation follows the pre-activation transformation of a standard FNO layer \citep{li2021fourier}, but factorising the spectral kernel $K^\mathrm{lin}$ according to \citet{kolda2009tensor}, $\mathcal{S}_\theta$ closely resembles \citet{kossaifi2024tfno}. Specifically, $\mW_\mathrm{loc}h$ performs pointwise linear channel mixing in physical space, while $K^\mathrm{lin}(k)\widehat{h}(k)$ performs linear channel mixing independently at each Fourier frequency. Crucially, unlike a complete FNO layer, $\mathcal{S}_\theta$ does not include the subsequent non-linear activation, as it would inherently render the pathway non-linear, destroying its intended role as a pure linear PDE surrogate.
        To update the state from layer $l$ to $l+1$, the incoming representation $h^{(l)}$ is first pre-normalised via $h = \operatorname{Norm}(h^{(l)})$ and then passed to both branches.
        The linear and non-linear outputs are fused, scaled by learned gating coefficients $c_\mathrm{S}$ and $c_\mathrm{P}$, and passed through a generic activation function $\sigma$ before updating the unnormalised residual stream:
        \begin{equation}
            \label{eq:parano-layer-update}
            h^{(l+1)} = h^{(l)} + \sigma\left(c_\mathrm{S}\mathcal{S}_\theta(h) + c_\mathrm{P} \mathcal{P}_\theta(u, v)\right).
        \end{equation}
        This layer allows the network to explicitly balance the contribution of linear and non-linear components, seamlessly integrating the spectral pathway with our theoretically-grounded paradifferential interactions.

    \section{The \ourbench, a benchmark for non-linear interactions}
    \label{sec:ourbench}
    \vspace{-1mm}
    In recent years, several benchmarks have been introduced to evaluate neural architectures on PDEs. Unfortunately, none were conceived to isolate and study the effects of algebraic complexity in the governing equations. For instance, Geo-PDE, initiated in \cite{li2021fourier} and later extended in \cite{li2023fourier}, became one of the most widely used benchmark for NOs on PDEs, but it evaluates models primarily across different geometries, with only two non-linear PDEs on a regular grid. Similarly, PDEBench \citep{takamoto2022pdebench} includes just one non-polynomial PDE, which is 1-D and local, while APEBench \citep{koehler2024apebench} is restricted to linear and semi-linear PDEs. Comprehensive collections of simulations like The Well \citep{ohana2024well} couple boundary conditions, multi-field interactions, and shocks, making it difficult to attribute model's gains directly to its handling of non-linearities. 

    \begin{figure}[t]
        \centering
        \includegraphics[width=\textwidth]{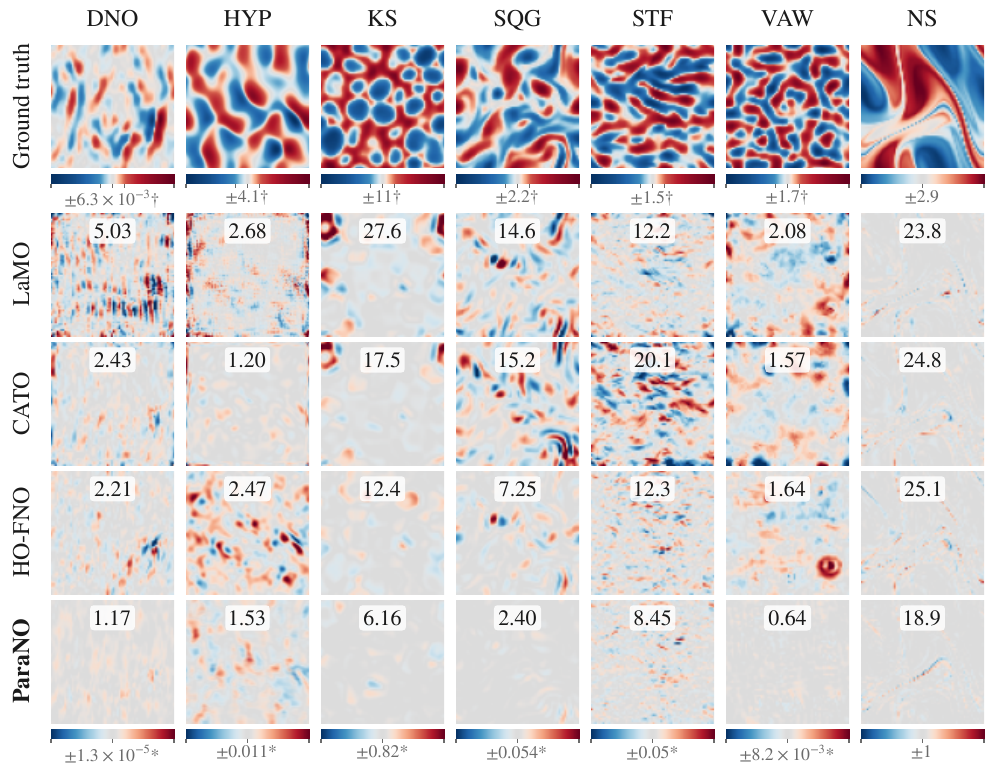}
        \vspace{-10pt}
        \caption{ Error maps on the \ourbench and Navier--Stokes on \our's median error sample. For each PDE (\textit{columns}), we report the Ground Truth output (\textit{top}) and pointwise relative $\ell^2$ errors across baselines (\textit{rows}). Colour bars marked with $^*$ are clipped and scaled at $99.5\%$, while those with $^\dagger$ use a symmetric logarithmic scale that is linear within $20\%$ of the maximum absolute value. Overlaid numbers indicate per-sample relative $\ell^2$ error.\vspace{-3mm}}
        \label{fig:median-errors}
    \end{figure}
    
    To ensure that NOs' architectural advantages stem solely from a model's capacity to resolve the mathematical complexity of diverse non-linear behaviours, we introduce the Non-Linear Six (The \ourbench). This benchmark comprises six learning tasks derived from non-linear PDEs simulated on periodic uniform grids to prevent geometric confounding factors.
    The \ourbench systematically spans the standard classes of PDE non-linearities. It includes two semi-linear evolution systems: surface quasi-geostrophic turbulence (SQG), featuring bilinear transport interactions, and the Kuramoto--Sivashinsky equation (KS), featuring a quadratic gradient non-linearity. Next, it features two quasi-linear systems: shear-thinning flow (STF), governed by non-polynomial fractional gradients, and a static hyperelasticity operator (HYP), involving negative and non-integer powers. Finally, we include two highly non-linear parameter-to-state mappings: viscoacoustic wave propagation (VAW) and the Dirichlet--Neumann operator (DNO). 
    While VAW and DNO simulate state evolutions that are technically linear, they represent highly non-linear mappings with respect to their heterogeneous input fields, testing a model's ability to process variable fractional orders and analytic non-polynomials, respectively. 
    Crucially, unlike heavily diffusive PDEs that globally smooth inputs, all six tasks in the \ourbench are united by their requirement to actively sustain, couple, and resolve high-frequency spectral information.
    A detailed description of the \ourbench is provided in \cref{app:ourbench}, while a visual depiction of arbitrary target functions is depicted in \cref{fig:median-errors}~(\textit{top}).

 \vspace{-1mm}
\section{Experiments}
    \label{sec:experiments}
\vspace{-1mm}
    \paragraph{Datasets}
        We conduct experiments across three datasets: Geo-PDE~\citep{li2021fourier,li2023fourier}, The Well~\citep{ohana2024well}, and our newly proposed \ourbench (\cref{sec:ourbench}). Although the PDEs in Geo-PDE and The Well are not primarily designed to isolate the algebraic non-linearities targeted by our model, we include them due to the broad adoption of the former and the focus on real-world applications of the latter. In particular, from Geo-PDE we include the natively gridded Navier--Stokes (non-linear) and Darcy flow (state-linear) data, as well as the plasticity, airfoil, and pipe simulations computed on geometric meshes and subsequently interpolated onto uniform grids. From The Well, we select the Rayleigh-Bénard convection and shear flow benchmarks. Across the three datasets, tasks are formulated either as autoregressive temporal rollouts (e.g., Navier–Stokes, SQG, and shear flow) or as static parameter-to-state and boundary operator mappings (e.g., Darcy flow, DNO, and hyperelasticity). Detailed specifications for all tasks are provided in \cref{app:geo-pdes}.
        
    \paragraph{Implementation Details}
        \our runs on all PDEs and datasets using the same loss (i.e., mean relative $\ell^2$) and core architecture specifications, which showcases the robustness of our method. 
        We use depth 7 at a width bisected so that the final model has 2M parameters.
        The settings below apply to Geo-PDE and The Well; on \ourbench, we select the learning rate, batch size, and non-linear branch modes using the validation split.
        We train with AdamW (weight decay $10^{-5}$, $\beta_2 = 0.999$) at batch size 8 for 500 epochs, and we use a standard \texttt{OneCycle} scheduler with a max learning rate of $2\times10^{-3}$. Both the linear and non-linear branches' kernels use a rank of 8. Normalisation and activation function within each ParaLayer are RMSNorm and GeLU, respectively. We use all modes up to Nyquist for the non-linear branch, and $50\%$ of the full Nyquist modes in each dimension for the linear branch. %

        \begin{table}[t]
            \centering
            \caption{Mean and standard deviation $\ell^2$ errors ($\times 10^{-3}$) over three seeds on the Geo-PDE suite. While re-trained, most baselines retain their original codebase, hyperparameters, and parameter count. Exceptions are CATO, which was reimplemented, and Plasticity, for which we report numbers from the original papers. Colours indicate \colorbadge{cOrange}{first}, \colorbadge{cBlue}{second} and \colorbadge{cPink}{third} best results.}
            \vspace{-5pt}
            \small
            \setlength{\tabcolsep}{9.6pt}
            
            \begin{tabular}{l ccccc}
                \toprule
                & \multicolumn{2}{c}{Native Grids} & \multicolumn{3}{c}{Interpolated Geometries} \\
                \cmidrule(lr){2-3} \cmidrule(lr){4-6}
                 & \textsc{Navier--Stokes} & \textsc{Darcy} & \textsc{Plasticity$^*$} & \textsc{Airfoil} & \textsc{Pipe} \\
                \midrule
                Transolver & $116.23$ {\scriptsize $\pm 38.50$} & $5.45$ {\scriptsize $\pm 0.03$} & $1.20$ & $5.41$ {\scriptsize $\pm 0.44$} & $4.71$ {\scriptsize $\pm 0.24$} \\
                LaMO       & \cellcolor{cPink}$35.43$ {\scriptsize $\pm 3.31$} & \cellcolor{cBlue}$4.14$ {\scriptsize $\pm 0.19$} & $0.70$ & \cellcolor{cBlue}$4.59$ {\scriptsize $\pm 0.44$} & \cellcolor{cPink}$4.49$ {\scriptsize $\pm 0.33$} \\
                SAOT       & $43.99$ {\scriptsize $\pm 0.83$} & $5.01$ {\scriptsize $\pm 0.15$} & $0.80$ & $5.03$ {\scriptsize $\pm 0.17$} & $6.31$ {\scriptsize $\pm 0.40$} \\
                MSPT       & $53.38$ {\scriptsize $\pm 0.89$} & $11.15$ {\scriptsize $\pm 0.46$} & $1.00$ & $6.59$ {\scriptsize $\pm 0.34$} & \cellcolor{cOrange}$\mathbf{3.98}$ {\scriptsize $\pm 0.32$} \\
                CATO       & $41.87$ {\scriptsize $\pm 1.19$} & \cellcolor{cOrange}$\mathbf{3.87}$ {\scriptsize $\pm 0.05$} & \cellcolor{cBlue}$0.50$& \cellcolor{cOrange}$\mathbf{4.17}$ {\scriptsize $\pm 0.05$} & \cellcolor{cBlue}$4.03$ {\scriptsize $\pm 0.14$} \\
                HO-FNO     & \cellcolor{cBlue}$31.25$ {\scriptsize $\pm 0.20$} & $5.76$ {\scriptsize $\pm 0.43$} & \cellcolor{cPink}$0.60$ & \cellcolor{cPink}$4.90$ {\scriptsize $\pm 0.09$} & $5.77$ {\scriptsize $\pm 0.12$} \\
                \midrule
                \textbf{\our}       & \cellcolor{cOrange}$\mathbf{23.91}$ {\scriptsize $\pm 1.18$} & \cellcolor{cPink}$4.92$ {\scriptsize $\pm 0.14$} & \cellcolor{cOrange}$\mathbf{0.39}$ {\scriptsize $\pm 0.02$}& $5.71$ {\scriptsize $\pm 0.19$} & $5.45$ {\scriptsize $\pm 0.16$} \\
                \bottomrule
            \end{tabular}
            
            \vspace{-3mm}
            \label{tab:geofno-repro}
        \end{table}

    \paragraph{Main Results}
        We now evaluate \our on a diverse family of PDEs from linear to fully non-linear.
        Following common practice in the NO literature~\citep{tiwari2025latent, colagrande2026higher}, for the Geo-PDE dataset, we evaluate and compare models in terms of
        the relative $\ell_2$ test errors achieved on the final epoch. The Well and \ourbench include a validation split, so for the benchmarks belonging to these datasets, we report the test loss on the epoch with the lowest validation loss.
        Because published results on Geo-PDE are characterised by single-seed evaluations whose reported gains fall within noise margins, we re-evaluate all baselines across three random seeds, computing the mean and standard deviation. 
        Based on a systematic review of concurrent and \sota NOs, we benchmark against the best performing models on Geo-PDE: 
        Transolver~\citep{wu2024transolver}, LaMO~\citep{tiwari2025latent}, and SAOT~\citep{zhou2026saot}, alongside three concurrent models introduced within months of this submission: MSPT~\citep{curvo2026mspt}, CATO~\citep{cheng2026cato}, and HO-FNO~\citep{colagrande2026higher}.
        Baseline experiments on Geo-PDE retain the original codebase, hyperparameters, and parameter counts (\cref{tab:geofno-params}) of each model. 
        As CATO has not publicly released an official implementation at the time of writing, we faithfully reimplemented their architecture based on the paper's specification.
        Our re-evaluation in \cref{tab:geofno-repro} successfully reproduces the literature, with most discrepancies strictly bounded within $[0.70, 1.30]\times$ of the originally reported metrics (see \cref{tab:geofno-ratios} for a detailed reproducibility assessment). The sole exception is Plasticity, as we were unable to reproduce the baseline metrics despite extensive efforts, we report the originally published values for this task. For completeness, \cref{tab:geofno-extended} extends these benchmarks to include reported results from other prominent models.

        Across Geo-PDE (\cref{tab:geofno-repro}), \our excels on Native Grids containing active spectral mixing, improving upon HO-FNO by 23\% on Navier--Stokes. However, it underperforms relative to spatial methods (like CATO) on Darcy flow and most interpolated geometries. This is theoretically expected: although Darcy flow is a state-linear PDE used in a highly non-linear parameter-to-state mapping task, and thus apparently well posed to be solved with \our, its inverse operator is intensely smoothing, meaning high-frequency interactions are exponentially damped (see \cref{fig:geo-all-errors}). On the other hand, our ParaLayer is strictly engineered for systems where complex cross-frequency interactions are actively preserved, scattered, or cascaded. Similarly, for the interpolated geometries, \our achieves state-of-the-art on Plasticity but struggles on Airfoil and Pipe. Forcing these complex domains onto regular grids introduces spectral leakage that disproportionately disrupts \our, as these artifacts corrupt the clean frequency bands required to compute our dyadic cross-modulations.

        \begin{wraptable}[13]{r}[0pt]{0.51\linewidth}
        
        \vspace{-4mm}
        \caption{Mean and standard deviation $\ell^2$ test errors ($\times 10^{-3}$) on the epoch with the lowest validation error over three seeds on The Well's Rayleigh--B\'enard and shear flow benchmarks. Colours indicate \colorbadge{cOrange}{first}, \colorbadge{cBlue}{second} and \colorbadge{cPink}{third} best results.}
        \vspace{-5pt}
        \centering
        \small
        \begin{tabular}{l cc}
        \toprule
           & \textsc{Rayleigh--B\'enard} & \textsc{Shear flow} \\
        \midrule
            LaMO & \cellcolor{cPink}$70.90$ {\scriptsize $\pm 0.46$} & \cellcolor{cPink}$39.56$ {\scriptsize $\pm 0.69$} \\
            CATO & \cellcolor{cBlue}$66.22$ {\scriptsize $\pm 0.37$} & \cellcolor{cBlue}$32.14$ {\scriptsize $\pm 0.39$} \\
            HO-FNO & $79.05$ {\scriptsize $\pm 0.38$} & $48.49$ {\scriptsize $\pm 0.13$} \\
            FNO$\smash{^{(+)}}$ & $81.74$ {\scriptsize $\pm 0.56$} & $55.45$ {\scriptsize $\pm 0.78$} \\
        \midrule
            \textbf{\our} & \cellcolor{cOrange}$\mathbf{57.82}$ {\scriptsize $\pm 0.14$} & \cellcolor{cOrange}$\mathbf{25.03}$ {\scriptsize $\pm 0.35$} \\
        \bottomrule
        \end{tabular}
        \label{tab:well-results}
    
    \end{wraptable}
    
        We next evaluate the tight cluster of top-performing models on Navier--Stokes, the sole non-linear Geo-PDE benchmark without geometric confounders. Specifically, we advance LaMO, CATO, and HO-FNO, alongside FNO$\smash{^{(+)}}\!$, to The Well (\cref{tab:well-results}) and to The \ourbench (\cref{tab:paradiff-results}).
        With FNO$\smash{^{(+)}}\!$ we indicate a modernised FNO baseline equipped with pre-norm and residual connections \citep{colagrande2026higher} to ensure stable scaling. 
        On these experiments, all models have channel widths calibrated to enforce a uniform budget of 2M parameters. %
        On The Well, all other hyperparameters are retained from Navier--Stokes, without additional tuning.
        On both of The Well benchmarks, \our beats all selected baselines, suggesting that \our's theoretical framing carries over to benchmarks more closely mimicking real world applications.
        For The \ourbench experiments, all baselines and \our undergo per-PDE hyperparameter selection using the validation split, covering learning rate, batch size, and key model-specific settings (\cref{app:impl_details}).
        The \ourbench (\cref{tab:paradiff-results} and \cref{fig:median-errors}) further validates our structural hypothesis. \our achieves massive gains, achieving the lowest error on five of six benchmarks, with a margin over the strongest baseline from $1.56\times$ on STF (over HO-FNO) to a margin of $3.7\times$ on SQG (also over HO-FNO). Bony's decomposition perfectly matches these non-linearities by neatly separating the baseline linear advection from the cascading dyadic scale interactions. Conversely, \our is beaten by CATO on Hyperelasticity (HYP; $2.30$ vs $3.03$), as spatial attention likely better resolves the system's sharp, localised stress deformations \citep{upadhyay2026physics}.
        It is worth noting that on the initial three seed CATO runs, one of the seeds failed to converge for SQG, and VAW, while two seeds for DNO spiked early and spreaded out. To study how consistent this behavior is, we ran two more seeds on those three benchmarks, which did converge to the expected value. To reflect a typical run of the model, we report the median instead of the mean for CATO on those PDEs, and remark the observed behavior here.

        \begin{table}[t]
            \caption{Mean (median for $^{\dagger}$, with means $6.26$, $18.08$ and $7.62$) and standard deviation $\ell^2$ errors ($\times 10^{-3}$) on held-out test samples, at each run's best validation epoch, over three seeds (five for $^{\dagger}$) across the \ourbench.
            Colours indicate \colorbadge{cOrange}{first}, \colorbadge{cBlue}{second} and \colorbadge{cPink}{third} best results.}
            \vspace{-5pt}
            \centering
            \small
            \setlength{\tabcolsep}{7.1pt}
            
            \begin{tabular}{l cccccc}
            \toprule
               & \textsc{DNO} & \textsc{HYP} & \textsc{KS} & \textsc{SQG} & \textsc{STF} & \textsc{VAW} \\
            \midrule
                LaMO & $7.89$ {\scriptsize $\pm 0.16$} & $7.58$ {\scriptsize $\pm 0.09$} & $18.20$ {\scriptsize $\pm 0.19$} & $17.05$ {\scriptsize $\pm 0.49$} & \cellcolor{cPink}$16.56$ {\scriptsize $\pm 1.03$} & $3.54$ {\scriptsize $\pm 0.71$} \\
                CATO & $6.59$ {\scriptsize $\pm 2.02$}$^{\dagger}$ & \cellcolor{cOrange}$\mathbf{2.30}$ {\scriptsize $\pm 0.06$} & \cellcolor{cBlue}$10.08$ {\scriptsize $\pm 0.87$} & $14.78$ {\scriptsize $\pm 7.22$}$^{\dagger}$ & $23.18$ {\scriptsize $\pm 0.56$} & \cellcolor{cBlue}$1.56$ {\scriptsize $\pm 13.66$}$^{\dagger}$ \\
                HO-FNO & \cellcolor{cBlue}$4.10$ {\scriptsize $\pm 0.17$} & $4.83$ {\scriptsize $\pm 0.29$} & \cellcolor{cPink}$12.16$ {\scriptsize $\pm 0.17$} & \cellcolor{cBlue}$10.60$ {\scriptsize $\pm 0.09$} & \cellcolor{cBlue}$13.31$ {\scriptsize $\pm 0.39$} & \cellcolor{cPink}$1.70$ {\scriptsize $\pm 0.11$} \\
                FNO$\smash{^{(+)}}$ & \cellcolor{cPink}$4.11$ {\scriptsize $\pm 0.15$} & \cellcolor{cPink}$3.76$ {\scriptsize $\pm 0.04$} & $12.92$ {\scriptsize $\pm 0.42$} & \cellcolor{cPink}$12.47$ {\scriptsize $\pm 0.64$} & $17.71$ {\scriptsize $\pm 0.98$} & $2.19$ {\scriptsize $\pm 0.09$} \\
            \midrule
                \textbf{\our} & \cellcolor{cOrange}$\mathbf{1.36}$ {\scriptsize $\pm 0.05$} & \cellcolor{cBlue}$3.03$ {\scriptsize $\pm 0.21$} & \cellcolor{cOrange}$\mathbf{6.23}$ {\scriptsize $\pm 0.48$} & \cellcolor{cOrange}$\mathbf{2.83}$ {\scriptsize $\pm 0.20$} & \cellcolor{cOrange}$\mathbf{8.54}$ {\scriptsize $\pm 0.28$} & \cellcolor{cOrange}$\mathbf{0.72}$ {\scriptsize $\pm 0.04$} \\
            \bottomrule
            \end{tabular}
            
            \label{tab:paradiff-results}
            \vspace{-3mm}
            \end{table}

        To verify whether \our's gains stem from a structural advantage rather than parameter efficiency, we scale FNO$\smash{^{(+)}}\!$ on DNO to 2x, 4x, and 8x capacity, with all hyperparameters ported from Navier--Stokes. While FNO$\smash{^{(+)}}$'s error improves from 5.03 to 3.62 at 4M parameters, it strictly plateaus at 3.25 for 8M parameters and 3.28 for 16M parameters. In contrast, \our achieves an error of 1.79 at just 2M parameters, also with its Navier--Stokes hyperparameters. This represents a 45\% error reduction using 8x fewer parameters, confirming that \our's paradifferential architecture provides a fundamental inductive bias for resolving complex algebraic non-linearities that brute-force scaling cannot replicate. 
        Finally, the appendix provides a comprehensive ablation study (\cref{app:ablation}), an experimental evaluation of band dependence (\cref{app:shared-abl}), confirms \our's zero-shot resolution transfer capabilities (\cref{app:res-transfer}), and includes detailed spectral error analyses (\cref{app:spectra}) alongside extended qualitative results for all baselines (\cref{fig:geo-all-errors,fig:nl6-all-errors}).

    \section{Related work}
    \label{sec:related_work}

    PDE surrogate solvers have gained popularity due to their inference speed~\citep{kurth2023fourcastnet, li2023geometry} and their ability to learn unknown PDEs. Convolution based methods, such as TF-Net~\cite{wang2020towards} and U-Net~\citep{ronneberger2015unet}, alongside physics-informed neural networks (PINNs)~\citep{lagaris1998artificial, raissi2019physics, karniadakis2021physics}, were the first models used. However, they face clear limitations: PINNs still require knowing the form of the PDE beforehand and are notoriously difficult to optimise~\citep{krishnapriyan2021characterizing, wang2021understanding}, while CNN surrogates remain tied to a specific grid resolution.
    NOs~\citep{anandkumar2020neural, kovachki2023neural} address both issues: they are PDE-agnostic and robust to different resolutions~\citep{kovachki2024operator, azizzadenesheli2024neural}. NOs naturally fall into two classes: models operating in physical space, and models primarily operating in frequency space. The latter extend convolutions by leveraging the Fourier transform, an integral part of the PDE analysis literature~\citep{evans2010partial, bahouri2011fourier}.

    \paragraph{NOs operating in frequency space}
        The Fourier Neural Operator (FNO)~\citep{li2021fourier} relies on a spectral convolution that independently scales frequency modes~\citep{kovachki2023neural}. This methodological restriction is shared by numerous follow-up works, like U-FNO~\cite{wen2022u}, U-NO~\citep{rahman2023uno}, LSM~\citep{wu2023solving}, and notably TFNO \citep{kossaifi2024tfno}, which addresses poor parameter scaling via tensor decomposition. %
        SAOT~\citep{zhou2026saot} and AFNO~\citep{guibas2022efficient} apply linear attention and shared MLPs in frequency space, respectively, but their kernels remain diagonally restricted, %
        leaving cross-frequency coupling entirely implicit. DS-FNO~\citep{gao2025dynamic} tackles this by learning dynamic kernels capable of mixing modes, but they remain unstructured and lack a theoretical underpinning. HO-FNO~\citep{colagrande2026higher} instead learns dense frequency convolutions; however, their kernels mix modes uniformly without differentiating the nature of the interaction. Wavelet-based operators (MWT~\citep{gupta2021multiwavelet}, WNO~\citep{tripura2023wavelet}) decompose inputs into scale-specific bands, but apply them to linear frequencies rather than mode couplings.
        \our, in contrast, explicitly models pairwise interactions according to Bony's decomposition. Rather than %
        relying on implicit activation-driven mixing (like FNO) or mixing modes uniformly (like HO-FNO), \our groups frequencies into interacting octaves and routes them directly through the distinct algebraic regimes depicted in \cref{fig:paraproduct}: the off-diagonal paraproducts ($T_u v$, $T_v u$) and the diagonal resonant band ($R(u,v)$). By factorising the kernel, it affords a distinct, structured response for each dyadic band while maintaining a separate linear branch.
    
    \paragraph{NOs operating in physical space}
        Early NOs performed kernel integration directly in physical space, via graph-based message passing~\citep{anandkumar2020neural}. Recently, physical space operators have shifted towards attention-based models, starting with linear-attention variants such as the Galerkin Transformer~\citep{cao2021choose} and GNOT~\citep{hao2023gnot}. Transolver~\citep{wu2024transolver} implements a kernel based on a sliced version of attention, which tackles the $\mathcal{O}(n^2)$ complexity of regular attention, infeasible for standard PDE grids. MSPT \citep{curvo2026mspt} uses a hierarchical, multi-scale attention, which also lowers complexity, and balances the learning of local and non-local interactions. CATO \citep{cheng2026cato} learns a chart that maps the physical coordinates to a learnt coordinate grid, and uses them as inputs to RoPE in axially separated attention, which improves its geometric adaptability. Finally, LaMO \citep{tiwari2025latent} introduces a Mamba inspired kernel~\cite{gu2024mamba} that is linear in complexity. Interestingly, as highlighted by \citet{colagrande2026higher}, most of these methods are not robust to different resolutions and do not have intrinsic super-resolution capabilities. Because these architectures focus heavily on spatial token routing rather than spectral interaction, their mechanisms are largely orthogonal to our paradifferential framework and could, in principle, be integrated into our spatial lifting and projection layers.

    \paragraph{NOs across domains and applications}
        NOs have expanded beyond learning benchmark PDEs~\citep{azizzadenesheli2024neural}. Prominent applications include weather and climate forecasting~\citep{bonev2023spherical, kurth2023fourcastnet}, clinical MRI reconstruction~\citep{jatyani2025unified}, infinite-resolution image generation~\citep{bond2024infty}, and many others. 
        A growing body of research extends NOs to non-Euclidean domains: learning different geometries~\citep{li2023geometry, li2023scalable}, extending to graphs~\citep{li2020multipole}, and tackling topological domains~\citep{bastian2026topological}.
        Concurrently, models outside the NO branding, like DiffusionNet~\citep{sharp2022diffusionnet} and UV3-TeD~\citep{foti2024uv}, also share their discretisation agnostic and function-to-function properties to process non-uniformly sampled data on manifold surfaces.  

    \section{Discussion \& conclusion}
    \label{sec:conclusion}

    We introduced \our, a neural operator grounded in paradifferential calculus that isolates quadratic scale interactions into distinct dyadic bands. By coupling these scale-conditioned non-linear responses with a dedicated linear pathway, \our explicitly mirrors the algebraic structure of non-linear PDEs. Empirically, \our achieves state-of-the-art results on active spectral cascades, reducing errors by up to $3.7\times$ on the \ourbench suite, improving upon HO-FNO by 23\% on Navier--Stokes, and outperforming all evaluated baselines on both The Well benchmarks. As theoretically expected, \our yields to spatial methods on intensely smoothing operators like Darcy flow. Our ablations confirm these gains stem from our holistic architectural design rather than band dependence alone. Ultimately, these results validate structured dyadic interactions as a powerful, targeted inductive bias for algebraic non-linearities, rather than a universal replacement for geometry-aware models.
    
    \paragraph{Future work}
    In the future, we aim to leverage attention architectures to combine technical advancements achieved by \sota methods like~\cite{cheng2026cato} with our spectral operator. We will also investigate more efficient implementations of the band-wise interaction construction, which currently accounts for most of \our’s runtime. In addition, since handling irregular domains and complex boundaries is essential for real-world physical simulations, future work will also focus on extending our paradifferential framework to operate on non-uniformly sampled signals defined on Riemannian manifolds and meshes by taking advantage of recent advancements such as \cite{Verninas2026CVPR,foti2026heat,pang2026learning,klainerman2006geometric}. Adapting these frequency-separation techniques to non-periodic geometries represents a critical next step for extending our algebraic priors to general-purpose, geometry-aware neural operators.

    \subsubsection*{AI use statement}
    In this work, we used generative AI tools for 
    polishing writing, but no text was freely generated by AI and there was supervision on every suggested minor edit. They were also used for specific implementation tasks, such as documenting the code, vendoring baseline models, and creating plots, but all code was reviewed and nothing was generated without explicit approval.
    No generative AI output was used to produce experimental results, and we reviewed, tested and validated all generated code before using it. In particular, every dataset had to pass the solver verification checks described in \cref{app:ourbench}.
    We take responsibility for the final content of this work, including text, claims or artifacts produced with the aid of generative AI.

\subsubsection*{Reproducibility statement}
    To ensure the full reproducibility of our results, we provide the complete source code, including training scripts, model architectures, and the data generation pipeline for The \ourbench, in the supplementary material. A comprehensive breakdown of architectural configurations, initialization schemes, and training hyperparameters for \our across all datasets is provided in \cref{tab:hpp-details} and \cref{app:ablation}. For our baseline evaluations, models were re-trained across multiple seeds using their original codebases. Whenever we identified discrepancies between the reported hyperparameters in the literature and those specified within the official codebase, only the best-performing settings were reported. Detailed parameter counts and a strict reproduction fidelity assessment for these baselines are documented in \cref{tab:geofno-params} and \cref{tab:geofno-ratios}. Finally, exhaustive descriptions of dataset generation, physical constants, and numerical validation checks for our proposed benchmark are available in \cref{app:ourbench}.

\ificlrfinal   
\subsubsection*{Acknowledgements}
    The title of this paper was confirmed by Jean-Michel Bony. The authors thank Jean-Michel for the interaction. 
    S. Foti and S. Zafeiriou were supported by the Turing AI Fellowship MAGAL (EP/Z534699/1). T. Birdal was supported by a UKRI Future Leaders Fellowship [grant number MR/Y018818/1].
    S. Foti, S. Zafeiriou, and T. Birdal were also supported by the EPSRC Project GNOMON (EP/X011364/1). 
\fi

    \bibliography{main}
    \bibliographystyle{iclr2027_conference}
    
    \clearpage
\appendix

\setcounter{figure}{0}
\setcounter{table}{0}
\setcounter{equation}{0}

\renewcommand{\thesection}{A}
\renewcommand{\thefigure}{A\arabic{figure}}
\renewcommand{\thetable}{A\arabic{table}}
\renewcommand{\theequation}{A\arabic{equation}} %

\section*{Appendix}

\subsection{Detailed comparison between \our and HO-FNO}
    \label{app:vshofno}

    \textbf{Higher-Order FNO} (HO-FNO) \citep{colagrande2026higher} models non-linear frequency mixing by generalising the spectral convolution to an order-$n$ polynomial. For a quadratic interaction ($n=2$), the HO-FNO layer acting on a latent state $h$ evaluates as:
    \begin{equation}
      \mathcal{K}h = \mathcal{F}^{-1}\left(\boldsymbol{R}_k \odot \mathcal{T}_M\left[ \mathcal{F}\Big[ \mathcal{F}^{-1}(\boldsymbol{W}_1 \widehat{h}) \cdot \mathcal{F}^{-1}(\boldsymbol{W}_2 \widehat{h}) \Big] \right]\right),
      \label{eq:hofno-layer}
    \end{equation}
    
    where $\widehat{h} = \mathcal{F}[h]$, $\boldsymbol{W}_1, \boldsymbol{W}_2 \in \mathds{C}^{C\times C}$ are channel mixing matrices, $\cdot$ denotes pointwise spatial multiplication, $\mathcal{T}_M$ truncates to $M$ modes, and $\boldsymbol{R}_k$ is a depthwise spectral weight. By multiplying fields before filtering, HO-FNO applies a single kernel to the monolithic product, treating all frequency interactions identically regardless of their relative scales.

    \paragraph{Theoretical Collapse of HO-FNO}
        The core theoretical distinction between \our and HO-FNO is scale awareness. Because Littlewood--Paley projectors form a partition of unity ($\sum_n \Delta_n = \mathrm{Id}$), enforcing a uniform spectral kernel across all dyadic bands and regimes (i.e., $K_m^\alpha(k) = K(k)$) collapses \our into HO-FNO's exact quadratic operator:
        \begin{align}
          \mathcal{P}_\theta(u, v) &= \mathcal{F}^{-1}\left[ K(k) \sum_m \left( \widehat{q}_m^{\;\mathrm{LH}}(k) + \widehat{q}_m^{\;\mathrm{HL}}(k) + \widehat{q}_m^{\;\mathrm{R}}(k) \right) \right] \nonumber \\
          &= \mathcal{F}^{-1}\Big[ K(k) \mathcal{F}[uv] \Big] = \mathcal{F}^{-1}\Big[ K(k) \mathcal{F}\Big[ \mathcal{F}^{-1}(\boldsymbol{W}_1 \widehat{h}) \cdot \mathcal{F}^{-1}(\boldsymbol{W}_2 \widehat{h}) \Big] \Big].
        \end{align}
        This demonstrates that HO-FNO's quadratic layer is a strictly scale-agnostic special case of our paradifferential branch, modulating a monolithic product with a single uniform kernel.

    \paragraph{Theoretical and Structural Advantages}
        By relying on a uniform kernel, HO-FNO treats smooth asymmetric modulations and chaotic resonant interactions identically. \our resolves this through Bony's paradifferential calculus, assigning independent, scale-aware kernels ($\smash{K_m^{\mathrm{LH}}, K_m^{\mathrm{HL}}, K_m^{\mathrm{R}}}$) to distinct physical regimes. 
        Structurally, \our introduces two further improvements. Firstly, HO-FNO restricts dense channel mixing ($C \times C$) strictly to the input projections $\boldsymbol{W}_i$, using purely depthwise spectral kernels $\boldsymbol{R}_k$. Conversely, \our incorporates dense channel mixing dynamically at every frequency band via a free-mode factorised kernel (\cref{eq:parano-kernel-factorisation}), yielding high expressivity without the $\mathcal{O}(C^2 M^d)$ parameter explosion of dense tensors. Secondly, HO-FNO lacks a separate baseline branch, forcing its polynomial pathway to simultaneously approximate both linear and non-linear PDE dynamics. \our explicitly separates these dynamics through a dedicated linear spectral branch $\mathcal{S}_\theta$, the removal of which degrades performance significantly (\cref{app:ablation}). Ablating these components confirms that whilst these structural improvements provide a strong architectural foundation, the dyadic decomposition of non-linear interactions remains a fundamental inductive bias driving performance. 
        Finally, explicit higher-order polynomials ($n>2$) in HO-FNO strictly compound the scale-agnostic limitations of its uniform kernel. \our instead resolves arbitrary higher-order interactions compositionally. By stacking bilinear layers, the network naturally constructs complex dynamics whilst strictly preserving scale separation at every depth.

\subsection{Additional implementation details}
    \label{app:impl_details}
    
    \paragraph{Filters Construction}
        In our implementation, the band-pass masks $\Phi_n(k)$ are constructed using a smooth cosine-squared function. This provides strict compact support in the frequency domain whilst avoiding the spatial ringing (Gibbs phenomenon) associated with sharp cutoffs. Let $\gamma \in (0, 1)$ be a hyperparameter defining the transition overlap width. For a given frequency wavenumber magnitude $|k|$ and octave band $n \ge 0$, we define a normalised radial position:
        \begin{equation}
            p_n(|k|) = \max\left(0, \, \min\left(1, \, \frac{|k| 2^{-n} - \gamma}{1 - \gamma}\right)\right).
        \end{equation}
        The cumulative low-pass filter mask, corresponding to the operator $S_n$, is defined in the Fourier domain as $S_n(k) = \cos^2\left( \frac{\pi}{2} p_n(|k|) \right)$. By convention, $S_n(k) = 0$ for $n < 0$. This filter evaluates to $1$ for frequencies up to $\gamma 2^n$, decays smoothly, and vanishes completely for $|k| \ge 2^n$.
        
        The band-pass mask $\Phi_n(k)$, which isolates the octave $\Delta_n$, is then computed by taking the difference between successive low-pass filters:
        \begin{equation}
            \Phi_n(k) = S_n(k) - S_{n-1}(k).
        \end{equation}
        By construction, this ensures a perfect partition of unity across the spectrum. To ensure all frequencies up to the Nyquist limit are captured on a discretised grid with a maximum of $J$ resolved bands, the final high-frequency mask is computed as the remainder $\Phi_J(k) = 1 - S_{J-1}(k)$.

    \paragraph{Initialisation}
        As previously detailed in \cref{sec:parano}, the linear and non-linear branches within each ParaLayer are combined according to $c_\mathrm{S}\mathcal{S}_\theta(h) + c_\mathrm{P} \mathcal{P}_\theta(u, v)$, with $c_\mathrm{S}$ and $c_\mathrm{P}$ being learnable scalars and $h = \operatorname{Norm}(h^{(l)})$ being the normalised hidden function later split into the interacting factors $u$ and $v$. The non-linear branch is sensitive to the input norm and is prone to vanishing or exploding if uncontrolled, so to reduce variance, initialisation is performed by calibrating both branches. One batch is run through \our, and the learned gating coefficient $c_\mathrm{P}$ is adjusted so that the norm of the non-linear branch's output at each layer becomes half that of the linear branch. Then, both coefficients $c_\mathrm{P}$ and $c_\mathrm{S}$ are jointly multiplied by $|\text{layer input}|/|\text{layer output}|= | h^{(l)}|/|h^{(l+1)}|$, clamped to $[10^{-3},10^{3}]$. All spectral components (i.e., the paraproduct and linear branch spectral kernels, as well as the factor projections that construct $u$ and $v$) are initialised from a complex normal distribution. All real parameters (i.e., lift, project, and the pointwise local operation in the linear layer) are initialised from a uniform distribution.

    \paragraph{Model and training details}
        The lift and project components of the model are one layer $1\times1$ convolutions. Grid coordinates are appended to the input on Darcy, Plasticity, Airfoil and Pipe, and on Rayleigh--B\'enard. On Plasticity, the 20 output timesteps are queried one at a time through a sinusoidal time embedding, with one optimiser step per query. All relevant hyperparameters are displayed in \cref{tab:hpp-details}. Plasticity misses branch calibration since it requires a time input.

   \begin{table}[hb]
    \centering
    \caption{Hyperparameter and implementation details of \our on all benchmarks. On \ourbench, the learning rate, batch size and paraproduct modes are tuned per PDE; modes are given as a fraction of the full spectrum.}
    \label{tab:hpp-details}
    \footnotesize
    \setlength{\tabcolsep}{3pt}
    \begin{adjustbox}{max width=\linewidth}
    \rowcolors{4}{gray!6}{white}
    \begin{tabular}{ll ccccc cc cccccc}
        \toprule
            \multicolumn{2}{c}{\multirow{2}{*}{\textsc{Configuration}}} & \multicolumn{5}{c}{\textsc{Geo-PDE}} & \multicolumn{2}{c}{\textsc{The Well}} & \multicolumn{6}{c}{\textsc{The \ourbench}} \\
            \cmidrule(lr){3-7}\cmidrule(lr){8-9}\cmidrule(lr){10-15}
            \multicolumn{2}{c}{} & \textsc{NS} & \textsc{Darcy} & \textsc{Plasticity} & \textsc{Airfoil} & \textsc{Pipe} & \textsc{RB} & \textsc{Shear} & \textsc{DNO} & \textsc{HYP} & \textsc{KS} & \textsc{SQG} & \textsc{STF} & \textsc{VAW} \\
        \midrule
            \multirow{11}{*}{\rotatebox[origin=c]{90}{\textsc{Architecture}}}
             & Layers & \multicolumn{13}{c}{7} \\
             & Width & 83 & 82 & 80 & 74 & 77 & 81 & 82 & 84 & 79 & 86 & 85 & 85 & 86 \\
             & Parameters (M) & 1.98 & 1.99 & 1.90 & 1.99 & 1.98 & 1.99 & 2.00 & 2.02 & 2.01 & 1.99 & 2.00 & 2.02 & 1.99 \\
             & Normalisation & \multicolumn{13}{c}{RMSNorm} \\
             & Activation & \multicolumn{13}{c}{GeLU} \\
             & Lift / projection & \multicolumn{13}{c}{$1\times1$ convolution} \\
             & Rank (linear / paraproduct) & \multicolumn{13}{c}{8 / 8} \\
             & Paraproduct modes & \multicolumn{5}{c}{$100\%$} & \multicolumn{2}{c}{$100\%$} & $100\%$ & $87.5\%$ & $37.5\%$ & $62.5\%$ & $75\%$ & $37.5\%$ \\
             & Linear modes & \multicolumn{13}{c}{$50\%$} \\
             & Padding / drop path & \multicolumn{13}{c}{None} \\
             & Time embedding & -- & -- & Sinusoidal & -- & -- & -- & -- & -- & -- & -- & -- & -- & -- \\
         \midrule
             \multirow{11}{*}{\rotatebox[origin=c]{90}{\textsc{Training}}}
             & Loss & \multicolumn{13}{c}{Relative $\ell_2$} \\
             & Epochs & \multicolumn{13}{c}{500} \\
             & Batch size & \multicolumn{5}{c}{8} & \multicolumn{2}{c}{8} & 4 & 2 & 4 & 2 & 4 & 2 \\
             & Optimiser & \multicolumn{13}{c}{AdamW} \\
             & $\beta_1$ / $\beta_2$ / $\epsilon$ & \multicolumn{13}{c}{$0.95\to0.85\to0.95$ / $0.999$ / $10^{-8}$} \\
             & Weight decay & \multicolumn{13}{c}{$10^{-5}$} \\
             & Scheduler & \multicolumn{13}{c}{\texttt{OneCycle}, 30\% warm-up from peak$/25$, annealed to peak$/(2.5\times10^{5})$} \\
             & Peak LR ($\times10^{-3}$) & \multicolumn{5}{c}{2} & \multicolumn{2}{c}{2} & 9.7 & 0.97 & 3.4 & 3.9 & 6.9 & 8.8 \\
             & Gradient clipping & \multicolumn{13}{c}{None} \\
             & Branch calibration & \checkmark & \checkmark & $\times$ & \checkmark & \checkmark & \multicolumn{2}{c}{\checkmark} & \multicolumn{6}{c}{\checkmark} \\
        \bottomrule
    \end{tabular}
    \end{adjustbox}
\end{table}

    \paragraph{Hyperparameter tuning}
        On The \ourbench, LaMO, CATO, HO-FNO and \our are tuned per PDE with the tree-structured Parzen estimator (TPE) \citep{bergstra2011algorithms}. Every model searches the learning rate (log-uniform in $[10^{-4}, 10^{-2}]$) and batch size ($\{2, 4, 8, 16\}$), plus its own key hyperparameters: the retained modes and interaction order (2 or 3) for HO-FNO, the number of latent tokens for LaMO, the physics-informed loss for CATO, and the non-linear branch modes for \our. 
        All other settings are retained from each model's Navier--Stokes configuration.
        Since FNO$\smash{^{(+)}}$ incorporates the pre-norm and residual refinements used by HO-FNO, we derive its candidates from HO-FNO's best order-2 and order-3 configurations, set the interaction order to 1, and retain the one with lower validation error.
        Each study runs 24 trials of 200 epochs with median pruning; the configurations within $10\%$ of the best, at most four, are then retrained for 500 epochs, and the one with the lowest validation error is selected. \our receives half the trials and a single retrained candidate. 
        The final \ourbench\ configurations are reported in \cref{tab:baseline-hpp} for the baselines and \cref{tab:hpp-details} for \our.

\begin{table}[hb]
    \centering
    \caption{Hyperparameters of the baselines on The \ourbench\ selected by the tuning protocol. FNO$\smash{^{(+)}}$ runs HO-FNO's best configuration of the listed interaction order at order 1; on DNO both orders' best is the same configuration. Modes are given as a percentage of the full spectrum on each axis.}
    \label{tab:baseline-hpp}
    \footnotesize
    \setlength{\tabcolsep}{3pt}
    \begin{adjustbox}{max width=\linewidth}
    \rowcolors{4}{gray!6}{white}
    \begin{tabular}{ll cccccc}
        \toprule
            \multicolumn{2}{c}{\textsc{Configuration}} & \textsc{DNO} & \textsc{HYP} & \textsc{KS} & \textsc{SQG} & \textsc{STF} & \textsc{VAW} \\
        \midrule
             & HO-FNO order taken & 2, 3 & 2 & 3 & 2 & 3 & 2 \\
             & Modes & $50\%$ & $25\%$ & $50\%$ & $50\%$ & $100\%$ & $87.5\%$ \\
             & Batch size & 8 & 4 & 8 & 8 & 8 & 2 \\
            \multirow{-4}{*}{\rotatebox[origin=c]{90}{\textsc{FNO}$\smash{^{(+)}}$}}
             & Peak LR ($\times10^{-3}$) & 1.0 & 0.90 & 1.0 & 1.0 & 4.3 & 1.6 \\
        \midrule
             & Interaction order & 2 & 2 & 2 & 3 & 2 & 2 \\
             & Modes & $50\%$ & $25\%$ & $50\%$ & $75\%$ & $100\%$ & $62.5\%$ \\
             & Batch size & 8 & 4 & 2 & 2 & 16 & 2 \\
            \multirow{-4}{*}{\rotatebox[origin=c]{90}{\textsc{HO-FNO}}}
             & Peak LR ($\times10^{-3}$) & 1.0 & 0.90 & 0.21 & 0.31 & 6.9 & 1.2 \\
        \midrule
             & Latent tokens & 1024 & 1024 & 4096 & 4096 & 4096 & 4096 \\
             & Batch size & \multicolumn{6}{c}{2} \\
            \multirow{-3}{*}{\rotatebox[origin=c]{90}{\textsc{LaMO}}}
             & Peak LR ($\times10^{-3}$) & 0.92 & 0.36 & 1.8 & 1.6 & 1.5 & 1.2 \\
        \midrule
             & Physics-informed loss & \multicolumn{6}{c}{Off} \\
             & Batch size & \multicolumn{6}{c}{2} \\
            \multirow{-3}{*}{\rotatebox[origin=c]{90}{\textsc{CATO}}}
             & Peak LR ($\times10^{-3}$) & 5.3 & 0.47 & 2.0 & 0.92 & 1.7 & 7.5 \\
        \bottomrule
    \end{tabular}
    \end{adjustbox}
\end{table}

\subsection{Ablation study}
    \label{app:ablation}
    This section evaluates the individual impact of four key architectural choices in \our: spectral kernel sharing across dyadic bands, factorisation of the paraproduct kernel, number of retained Fourier modes, and parametrisation of the linear branch.
    A single architectural choice is modified at a time relative to a baseline configuration. All models are constrained to a fixed budget of $2{,}000{,}000$ real degrees of freedom (counting complex parameters as two) at a fixed depth of $L=7$. Performance is reported as percentage test error compared to the full \our method.
    
\begin{figure}[t]
        \centering
        \includegraphics[width=\textwidth]{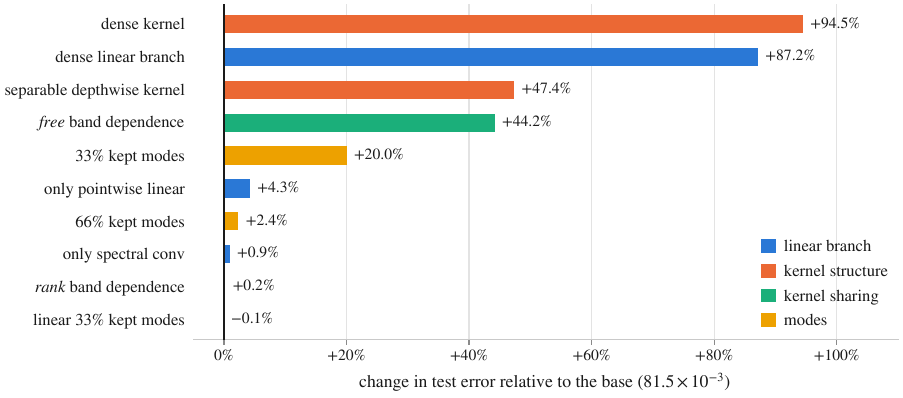}
        \caption{Ablation results as error relative to the full \our. Each experiment isolates a single factor of variation while reallocating channel width to maintain close to $2{,}000{,}000$ real parameters.\vspace{-3mm}}
        \label{fig:ablation-forest}
    \end{figure}

    Ablations are conducted on Navier--Stokes using a reduced training budget of $150$ epochs on $352$ data samples. Validation indicates that this reduced budget preserves relative model rankings and captures intermediate effects within $10.0\%$ of full protocol ratios. \cref{fig:ablation-forest} summarises the complete ablation results.

    \paragraph{Kernel Design}
        Full dense channel kernels are computationally infeasible under the specified parameter constraint, and scale very poorly with increased budget. At the baseline bandwidth,
        a dense kernel requires $7.58$M parameters at width 8. Keeping a third of the frequency bands and reducing depth to 4 affords a width of 29, and achieves a $1.9\times$ worse error. Depthwise separable kernels, which are the sum of a depthwise and a separable kernel, are feasible but perform poorly, increasing error by $1.5\times$.
        
        We then also compare three parameter-sharing strategies used during kernel construction: \textit{free modes} is the one described \cref{sec:parano} and adopted by our full \our model, \textit{free} represents keeping fully independent kernels for each band, and \textit{rank} builds a dictionary of 4 kernels with rank 2, and then each band keeps an independent, learnable coefficient vector that is used to combine the different kernels. \textit{Rank} stays approximately equal in the ablation, while \textit{free} parameter scaling causes it to resolve to width 29 and thus suffers a severe drop in performance.
    
    \paragraph{Linear Branch Architecture}
        Removing the spectral convolution from this branch slightly worsens performance, while removing the pointwise skip stays about equal. However, using a dense kernel for the linear branch forces the width to 21, and thus performs the worst out of all options. Reducing the modes of the branch barely affects performance.
    
    \paragraph{Retained Fourier Modes}
        The optimal frequency cut-off depends on the physical domain. Truncating retained modes to $66\%$ of the Nyquist frequency very slightly degrades accuracy on Navier--Stokes, while reducing to $33\%$ increases the loss to $1.2\times$ that of the base. A comparable band reduction on the linear branch has negligible effects.

\vspace{-1mm}
\subsection{Experimental evaluation of band dependence}
    \label{app:shared-abl}
    \vspace{-1mm}
    Since band dependence is one of the core architectural contribution of \our, we further investigate the importance of our final design on four of \ourbench's benchmarks (precisely, DNO, HYP, KS, and SQG) under the full training protocol, with three seeds per experiment, rather than only at the reduced budget above, and using the hyperparameters from Navier--Stokes for both options. To ablate it, the same kernel is used for every band, instead of having independent frequency vectors. Because the Littlewood--Paley decomposition is a partition of unity~\citet{metivier2008differential}, this reduces to one spectral convolution applied to all pairwise interactions.
    Results are displayed in \cref{tab:parano-shared}. Letting the kernel vary across bands reduces the loss on every benchmark, by $8.0\%$ on average.
    
    \begin{table}[t]
        \caption{Mean and standard deviation $\ell^2$ errors ($\times 10^{-3}$) over three seeds for \our with free opposed to shared modes, at 2M parameters. Bold marks the better result.}
        \vspace{-5pt}
        \centering
        \small
        \setlength{\tabcolsep}{4.5pt}
        
        \begin{tabular}{l cccccc}
        \toprule
           & \textsc{DNO} & \textsc{HYP} & \textsc{KS} & \textsc{SQG} \\
        \midrule
        \our (free modes) & $\mathbf{1.79}$ {\scriptsize $\pm 0.09$} & $\mathbf{3.36}$ {\scriptsize $\pm 0.15$} & $\mathbf{7.65}$ {\scriptsize $\pm 0.16$} & $\mathbf{4.14}$ {\scriptsize $\pm 0.07$} \\
        \our (shared) & $1.92$ {\scriptsize $\pm 0.13$} & $3.69$ {\scriptsize $\pm 0.18$} & $8.50$ {\scriptsize $\pm 0.51$} & $4.51$ {\scriptsize $\pm 0.22$}\\
        \bottomrule
        \end{tabular}
        
        \label{tab:parano-shared}
        \vspace{-4mm}
    \end{table}

    Kernels are also analysed to determine whether the model learns distinct representations per band. The per-band paraproduct kernels $\mK_m^\alpha$ similarity is computed as $|\langle \mK_m^\alpha, \mK_l^\alpha \rangle| / (\|\mK_m^\alpha \|\,\| \mK_l^\alpha \|)$, and averaged over band pairs. This similarity is measured on frequencies holding $99.9\%$ of a band's measured input of trained \our models. If the similarity sits significantly below 1, then the model exploits band dependence. Additionally, bands further apart should be less correlated, as their behaviours are more distinct.
    
\begin{figure}[H]
        \centering
        \includegraphics[width=\textwidth]{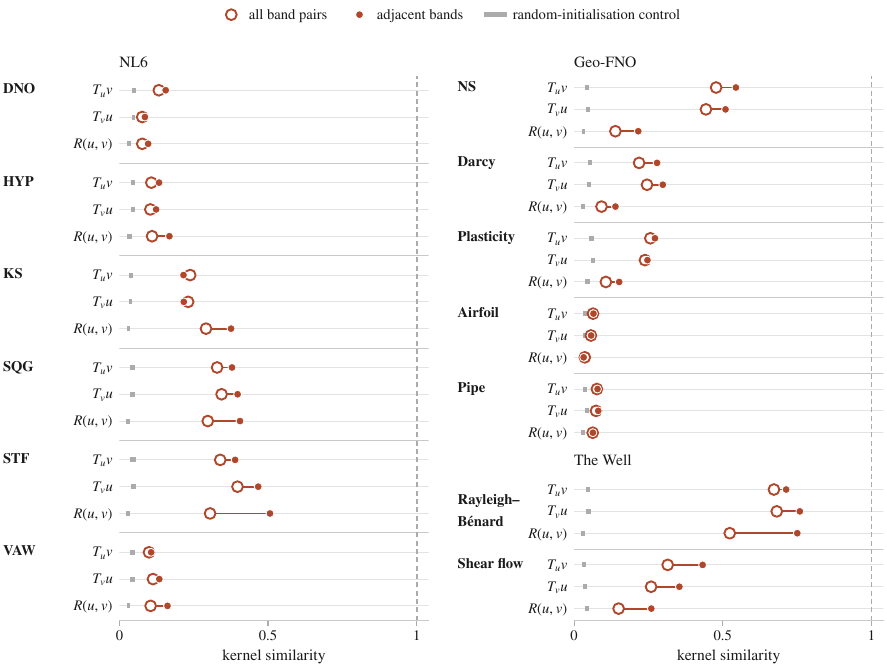}
        \caption{ Per-band paraproduct kernels $\mK_m^\alpha$ similarity, where $1$ implies an identical (shared) kernel. Hollow marks average over all band pairs and filled marks over adjacent bands only; grey bars are the control, the similarity after a random initialization.\vspace{-4mm}}
        \label{fig:band-similarity}
    \end{figure}

    Both predictions hold on almost every model (\cref{fig:band-similarity}). Similarity sits far below a shared kernel, all lower than $0.68$, yet above its random control on every term, so the bands learn related but distinct kernels rather than one shared kernel or unrelated ones. Restricting the average to adjacent bands raises similarity on 36 of 39 terms, and only lowers it on the two KS's paraproducts and Airfoil's remainder.

    \begin{table}[H]
\centering
\caption{Training cost on Navier--Stokes, every model on one NVIDIA L40S (48\,GB; PyTorch 2.12, CUDA 13.0).
NS error: test relative $L^2$ error, mean and sample standard deviation over seeds 42, 1 and 2, as in \cref{tab:geofno-extended}.
Params: real degrees of freedom, complex weights counted twice.
h\,/\,500\,ep: runtime hours for 500 epochs of training.
Peak GiB: largest GPU memory allocated during those steps.}
\vspace{-2mm}
\small
\setlength{\tabcolsep}{5pt}
\begin{tabular}{l cccc}
\toprule
\textsc{Operator} & \textsc{Params (M)} & \textsc{NS error} ($\times 10^{-3}$) & \textsc{h\,/\,500\,ep} & \textsc{Peak GiB} \\
\midrule
Transolver    & $11.23$ & $116.23$ {\scriptsize $\pm 38.50$}   & $15.6$          & $7.7$          \\
LaMO          & $10.06$ & $35.43$ {\scriptsize $\pm 3.31$}               & $\mathbf{12.8}$ & $7.8$          \\
SAOT          & $9.65$  & $43.99$ {\scriptsize $\pm 0.83$}               & $37.1$          & $13.7$         \\
MSPT          & $8.07$  & $53.38$ {\scriptsize $\pm 0.89$}               & $37.0$          & $\mathbf{5.3}$ \\
CATO          & $1.10$  & $41.87$ {\scriptsize $\pm 1.19$}               & $17.1$          & $11.0$         \\
HO-FNO        & $7.36$  & $31.25$ {\scriptsize $\pm 0.20$}               & $18.3$      & $23.6$     \\
\midrule
\textbf{\our} & $1.98$  & $\mathbf{23.91}$ {\scriptsize $\pm 1.18$}      & $50.7$      & $14.0$     \\
\bottomrule
\end{tabular}
\vspace{-4mm}
\label{tab:runtime}
\end{table}

\vspace{-1mm}
\subsection{Runtime Comparison}
\vspace{-1mm}
\cref{tab:runtime} displays the time taken for all baseline runs and \our, on L40S Nvidia GPUs, on the Navier--Stokes benchmark. \our has the longest runtime, around three times higher than all baselines but MSPT and SAOT, and $1.37\times$ higher than those. This higher runtime is mainly driven by the repeated computations across all bands, and the tensor decomposed kernel, which must be reconstructed on every iteration. The peak memory usage is comparable to SAOT, lower than HO-FNO's and higher than the rest. Future work will focus on improving \our's computational efficiency.

\subsection{Geo-PDE and The Well benchmark specifications}
    \label{app:geo-pdes}
    All benchmarks formulate a supervised learning problem: given a dataset $\{a_j, u_j\}_{j=1}^N$ generated by numerical solvers, the neural operator learns the mapping $\mathcal{G}^\dagger: a \mapsto u$. \cref{tab:geofno-suite} summarises the inputs, targets, grid discretisations, and dataset partitions. Elasticity is posed on an unstructured point cloud, outside the scope of this project, and is omitted.
    
    Rayleigh--B\'enard and shear flow come from The Well \citep{ohana2024well}, with one 20-frame window per trajectory and The Well's own splits. To keep both benchmarks at the scale of the other datasets, 
    every field is spectrally downsampled by retaining only the Fourier modes supported at the target resolution,
    from $512\times128$ and $256\times512$ to $128\times32$ and $64\times128$. Each 200 frame trajectory contributes a singe 20 frame window, sampled randomly for each trajectory, which becomes the 10 frame input and 10 frame output. Rayleigh--B\'enard convection is a phenomena that happens when a liquid is heated from below and cooled from above, which can cause convection currents, and is encountered in geophysics, engineering and astrophysics, among other fields. Shear flow describes when two layers of fluid move at different relative velocities, which lead to instabilities and turbulence, and is widely encountered in aerodynamics, and in oceanography and biomedicine \citep{ohana2024well}.
    
    \begin{table}[h]
        \centering
          \caption{Specifications for the five Geo-PDE benchmarks, and the two The Well benchmarks.}
        \small
        \begin{tabular}{lllcc}
            \hline
            \textbf{Benchmark} & \textbf{Input $a$} & \textbf{Target $u$} & \textbf{Mesh} & \textbf{Train / Test} \\
            \hline
            Darcy          & Permeability field   & Pressure field              & $85\times85$   & 1000 / 200 \\
            Navier--Stokes & 10 vorticity frames  & Next 10 frames              & $64\times64$   & 1000 / 200 \\
            Plasticity     & Die profile          & 20 steps $\times$ 4 fields  & $101\times31$  & 900 / 80 \\
            Airfoil        & Mesh coordinates     & Mach number field           & $221\times51$  & 1000 / 200 \\
            Pipe           & Mesh coordinates     & Horizontal velocity field   & $129\times129$ & 1000 / 200 \\
            Rayleigh--B\'enard & 10 frames $\times$ 4 fields & Next 10 frames & $128\times32$  & 1400 / 175 \\
            Shear flow     & 10 frames $\times$ 4 fields & Next 10 frames      & $64\times128$  & 896 / 112 \\
            \hline
        \end{tabular}
      
        \label{tab:geofno-suite}
    \end{table}

\begin{table}[H]
            \centering
            \caption{\cref{tab:geofno-repro} extended with published-only baselines, test relative
            $L^2$ error ($\times 10^{-3}$). The upper block reports
            the values compiled in \citet[Tab.~1]{cheng2026cato} and \citet[Tab.~2]{curvo2026mspt} to the precision published there, with --- marking a
            benchmark the paper does not report. Reproduced
            rows and \our are copied unchanged from \cref{tab:geofno-repro}.
            $^*$~Plasticity reports published values for every baseline, reproduced or not.}
            \small
            \setlength{\tabcolsep}{4pt}
            \begin{tabular}{l ccccc}
                \toprule
                \textsc{Operator}   & \textsc{Navier--Stokes}                                       & \textsc{Darcy}                                               & \textsc{Plasticity$^*$}            & \textsc{Airfoil}                                             & \textsc{Pipe} \\
                \midrule
                \multicolumn{6}{l}{\textit{Published, not reproduced}} \\
                FNO \cite{li2021fourier}               & $155.6$ & $10.8$ & ---    & ---    & ---    \\
                WMT \cite{gupta2021multiwavelet}               & $154.1$ & $8.2$  & $7.6$  & $7.5$  & $7.7$  \\
                U-FNO \cite{wen2022u}            & $223.1$ & $18.3$ & $3.9$  & $26.9$ & $5.6$  \\
                Geo-FNO \cite{li2023fourier}        & $155.6$ & $10.8$ & $7.4$  & $13.8$ & $6.7$  \\
                U-NO \cite{rahman2023uno}              & $171.3$ & $11.3$ & $3.4$  & $7.8$  & $10.0$ \\
                F-FNO \cite{tran2023factorized}            & $232.2$ & $7.7$  & $4.7$  & $7.8$  & $7.0$  \\
                LSM \cite{wu2023solving}               & $153.5$ & $6.5$  & $2.5$  & $5.9$  & $5.0$  \\
                Galerkin \cite{cao2021choose}     & $140.1$ & $8.4$  & $12.0$ & $11.8$ & $9.8$  \\
                HT-Net \cite{liu2024mitigating}          & $184.7$ & $7.9$  & $33.3$ & $6.5$  & $5.9$  \\
                OFormer \cite{li2023transformer}       & $170.5$ & $12.4$ & $1.7$  & $18.3$ & $16.8$ \\
                GNOT \cite{hao2023gnot}             & $138.0$ & $10.5$ & $33.6$ & $7.6$  & $4.7$  \\
                FactFormer \cite{li2023scalable} & $121.4$ & $10.9$ & $31.2$ & $7.1$  & $6.0$  \\
                ONO \cite{xiao2024improved}               & $119.5$ & $7.6$  & $4.8$  & $6.1$  & $5.2$  \\
                \midrule
                \multicolumn{6}{l}{\textit{Reproduced (\cref{tab:geofno-repro})}} \\
                Transolver & $116.23$ {\scriptsize $\pm 38.50$} & $5.45$ {\scriptsize $\pm 0.03$} & $1.20$ & $5.41$ {\scriptsize $\pm 0.44$} & $4.71$ {\scriptsize $\pm 0.24$} \\
                LaMO       & \cellcolor{cPink}$35.43$ {\scriptsize $\pm 3.31$} & \cellcolor{cBlue}$4.14$ {\scriptsize $\pm 0.19$} & $0.70$ & \cellcolor{cBlue}$4.59$ {\scriptsize $\pm 0.44$} & \cellcolor{cPink}$4.49$ {\scriptsize $\pm 0.33$} \\
                SAOT       & $43.99$ {\scriptsize $\pm 0.83$} & $5.01$ {\scriptsize $\pm 0.15$} & $0.80$ & $5.03$ {\scriptsize $\pm 0.17$} & $6.31$ {\scriptsize $\pm 0.40$} \\
                MSPT       & $53.38$ {\scriptsize $\pm 0.89$} & $11.15$ {\scriptsize $\pm 0.46$} & $1.00$ & $6.59$ {\scriptsize $\pm 0.34$} & \cellcolor{cOrange}$\mathbf{3.98}$ {\scriptsize $\pm 0.32$} \\
                CATO       & $41.87$ {\scriptsize $\pm 1.19$} & \cellcolor{cOrange}$\mathbf{3.87}$ {\scriptsize $\pm 0.05$} & \cellcolor{cBlue}$0.50$& \cellcolor{cOrange}$\mathbf{4.17}$ {\scriptsize $\pm 0.05$} & \cellcolor{cBlue}$4.03$ {\scriptsize $\pm 0.14$} \\
                HO-FNO     & \cellcolor{cBlue}$31.25$ {\scriptsize $\pm 0.20$} & $5.76$ {\scriptsize $\pm 0.43$} & \cellcolor{cPink}$0.60$ & \cellcolor{cPink}$4.90$ {\scriptsize $\pm 0.09$} & $5.77$ {\scriptsize $\pm 0.12$} \\
                \midrule
                \textbf{\our}       & \cellcolor{cOrange}$\mathbf{23.91}$ {\scriptsize $\pm 1.18$} & \cellcolor{cPink}$4.92$ {\scriptsize $\pm 0.14$} & \cellcolor{cOrange}$\mathbf{0.39}$ {\scriptsize $\pm 0.02$}& $5.71$ {\scriptsize $\pm 0.19$} & $5.45$ {\scriptsize $\pm 0.16$} \\
                \bottomrule
            \end{tabular}
            \label{tab:geofno-extended}
            \vspace{-3mm}
        \end{table}
\subsection{Geo-PDE benchmark and The Well additional results}
    \label{app:geo-maps}
    
    \paragraph{Extended Comparison with Published Baselines}
        \cref{tab:geofno-extended} extends \cref{tab:geofno-repro} with thirteen further baselines that were not reproduced, taking their numbers from the
        compilation in \cite[Tab.~1]{cheng2026cato} and \citet[Tab.~2]{curvo2026mspt}. No published-only baseline enters the top three on any benchmark.

    \paragraph{Parameter Counts}        
        \cref{tab:geofno-params} lists the real degrees of freedom of every model in
        \cref{tab:geofno-repro}, counting each complex parameter as two. Baselines use their authors' default
        configurations, so budgets are not matched across models.
        
        \begin{table}[H]
            \centering
            \caption{Real degrees of freedom of every model in \cref{tab:geofno-repro}, with complex parameters counted twice.}
            \vspace{-1.5mm}
            \small
            \setlength{\tabcolsep}{5pt}
            \begin{tabular}{l rrrrr}
            \toprule
            \textsc{Operator} & \textsc{Navier--Stokes} & \textsc{Darcy} & \textsc{Plasticity} & \textsc{Airfoil} & \textsc{Pipe} \\
            \midrule
            Transolver & $11{,}232{,}321$ & $2{,}826{,}945$ & $2{,}844{,}484$ & $2{,}810{,}817$ & $3{,}073{,}985$ \\
            LaMO       & $10{,}061{,}314$ & $1{,}145{,}986$ & $3{,}791{,}044$ & $1{,}144{,}825$ & $4{,}020{,}545$ \\
            SAOT       & $9{,}650{,}433$  & $2{,}694{,}017$ & $5{,}491{,}204$ & $6{,}058{,}689$ & $2{,}757{,}313$ \\
            MSPT       & $8{,}071{,}937$  & $1{,}042{,}561$ & $1{,}060{,}100$ & $1{,}026{,}433$ & $1{,}158{,}017$ \\
            CATO       & $1{,}102{,}723$  & $622{,}757$     & $1{,}726{,}162$ & $1{,}100{,}933$ & $622{,}949$ \\
            HO-FNO     & $7{,}362{,}049$  & $9{,}456{,}897$ & $2{,}533{,}636$ & $2{,}500{,}353$ & $6{,}235{,}905$ \\
            \midrule
            \textbf{\our} & $1{,}976{,}600$ & $1{,}994{,}081$ & $1{,}901{,}714$ & $1{,}986{,}947$ & $1{,}982{,}702$ \\
            \bottomrule
        \end{tabular}
        \vspace{-3mm}
        \label{tab:geofno-params}
        \end{table}

    \paragraph{Reproduction Fidelity}        
        We manage to reproduce the results published across most methods and baselines. We consider successfully reproduced runs those falling within $[0.70, 1.30]\times$ of the metrics reported in the literature.
        All six Plasticity reproductions fall outside this predefined range, with variations between $1.85$–$32\times$ the published results. For this reason, we decide to omit our results and report the original values instead. Besides Plasticity, of the 24 remaining reproducibility comparisons reported in \cref{tab:geofno-ratios}, 20 fall within $[0.70, 1.30]\times$ range with a median ratio of $1.05\times$. The remaining 4 are still within acceptable reproducibility standards and we those prefer to report our reproduced multi-seeded results.
        
        \begin{table}[H]
        \centering
        \caption{Ratio of each reproduced mean in \cref{tab:geofno-repro} to the value published for that cell in the source papers. Above $1.00\times$ means the reproduction is worse than the paper claims. Cells outside $[0.70, 1.3]\times$ are in bold.}
        \vspace{-1.5mm}
        \small
        \begin{tabular}{l ccccc}
            \toprule
            \textsc{Operator} & \textsc{Navier--Stokes} & \textsc{Darcy} & \textsc{Plasticity} & \textsc{Airfoil} & \textsc{Pipe} \\
            \midrule
            Transolver & $1.29\times$           & $0.96\times$          & $\mathbf{1.85\times}$  & $1.02\times$          & $\mathbf{1.43\times}$ \\
            LaMO       & $0.77\times$  & $1.06\times$          & $\mathbf{2.58\times}$  & $1.12\times$          & $1.18\times$ \\
            SAOT       & $\mathbf{0.64\times}$  & $1.02\times$          & $\mathbf{31.78\times}$ & $1.05\times$          & $1.00\times$ \\
            MSPT       & $0.84\times$           & $\mathbf{1.77\times}$ & $\mathbf{3.85\times}$  & $1.29\times$ & $1.28\times$ \\
            CATO       & $\mathbf{1.31\times}$  & $0.92\times$          & $\mathbf{4.24\times}$  & $1.02\times$          & $1.06\times$ \\
            HO-FNO     & $0.98\times$           & $1.11\times$          & $\mathbf{4.50\times}$  & $0.96\times$          & $1.18\times$ \\
            \bottomrule
        \end{tabular}
        \vspace{-3mm}
        \label{tab:geofno-ratios}
        \end{table}

\begin{figure}[H]
        \centering
        \includegraphics[width=\textwidth]{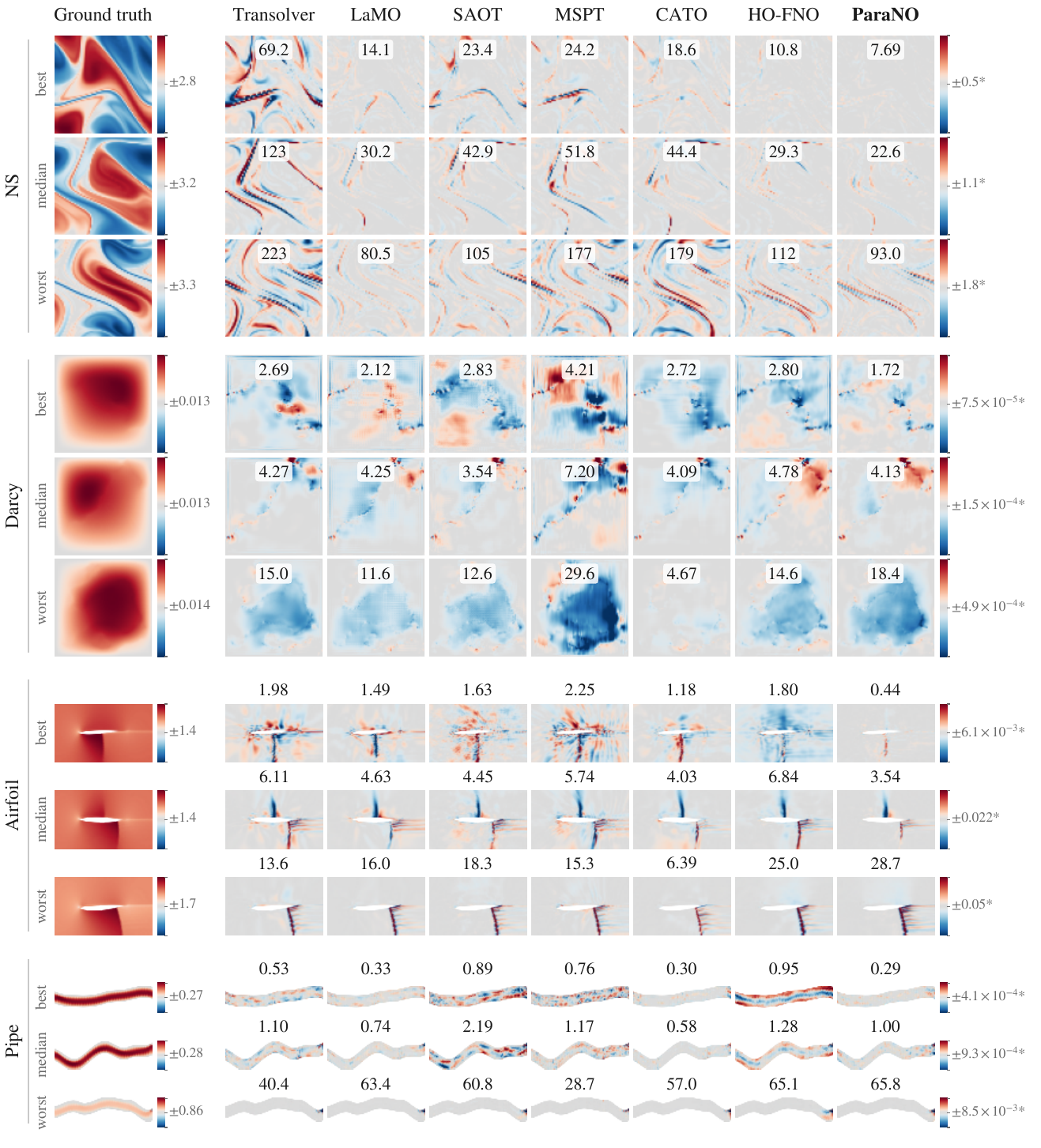}
        \caption{Geo-PDE error maps for all baselines. Error bars marked $\ast$ are clipped at the 99.5th percentile of the row's error magnitudes.}
        \label{fig:geo-all-errors}
    \end{figure}

\begin{figure}[t]
    \centering
    \includegraphics[width=\textwidth]{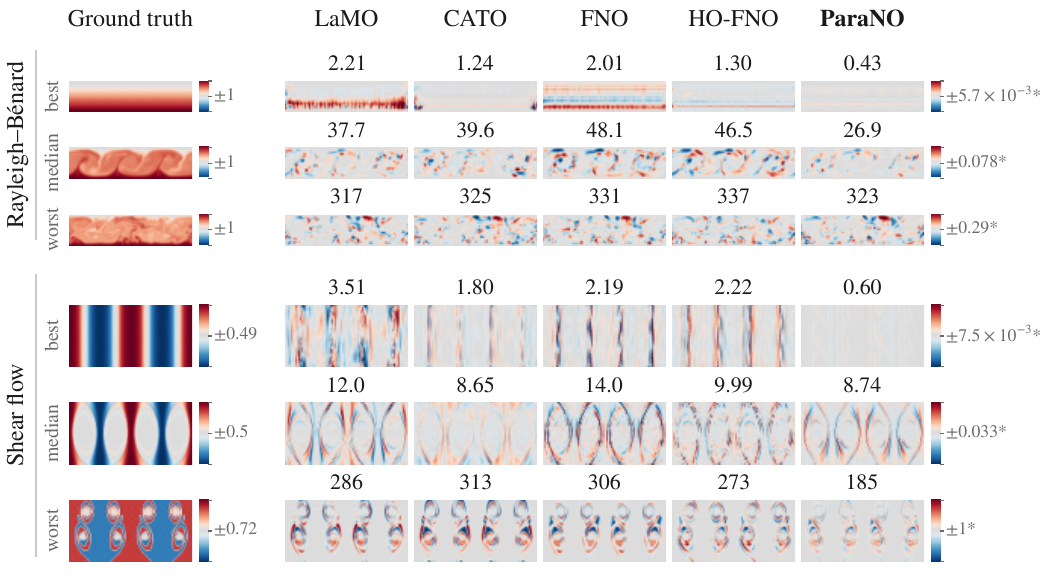}
    \caption{Error maps on The Well for all baselines. Error bars marked $\ast$ are clipped at the 99.5th percentile of the row's error magnitudes. Rayleigh--B\'enard is displayed with $x$ across and $z$ up, while shear flow with $y$ across and $x$ up.}
    \label{fig:well-error-maps}
\end{figure}

    \paragraph{Error Maps for All Baselines}
        We show the errors maps on The Well and Geo-PDE (except for Plasticity, the only benchmark where the baselines were not reproduced) for \our and all baseline models in \cref{fig:geo-all-errors} and \cref{fig:well-error-maps}.
        
\subsection{Detailed description of the \ourbench}
    \label{app:ourbench}
    
    The \ourbench comprises six PDE benchmarks with non-linear interactions (\cref{tab:paradiff-suite}), partitioned into four autoregressive rollout tasks and two static operator mappings. Each dataset contains 1{,}400 samples split into 1{,}000 training, 200 validation instances, and 200 test instances, with rollout trajectories generating 20 temporal frames for each sample: frames 1--10 are the input, and frames 11--20 the prediction target.

    \begin{table}[ht]
        \centering
        \small
        \caption{Summary of the \ourbench suite. Trajectory rollouts follow the standard Navier--Stokes protocol: 10 input frames stacked along channels, predicting 10 future steps autoregressively with one window per trajectory. Viscoacoustics appends static medium properties $(c_0, \log Q)$ as invariant input channels.}
        \begin{tabular}{lllc}
        \toprule
        \textbf{Benchmark} & \textbf{Input} & \textbf{Target} & \textbf{Grid}\\
        \midrule
        SQG & Surface buoyancy $[\theta]^{10}$ & Next 10 frames & $64\times64$\\
        KS & $[u]^{10}$ & Next 10 frames & $64\times64$\\
        STF & Velocity field $[u]^{10}$ & Next 10 frames & $64\times64$\\
        VAW & Pressure field $[p, \partial_t p]^{10}$, medium $(c_0, \log Q)$ & Next 10 frames of $[p, \partial_t p]$ & $64\times64$\\
        DNO & Surface state $[\eta, \psi]$ & Normal flux $G(\eta)\psi-|D|\psi$ & $64\times64$\\
        HYP & Displacement $u$ & Divergence $\operatorname{Div} P(F)$ & $128\times128$\\
        \bottomrule
        \end{tabular}
        
        \label{tab:paradiff-suite}
    \end{table}
    
    \paragraph{Construction}
        All benchmarks are formulated on the periodic two-torus $[0, L)^2$ ($L = 2\pi$, except for KS where $L = 16\pi$) discretised on uniform $N \times N$ spatial meshes with modal coordinates $k \in (2\pi/L)\{-N/2, \dots, N/2-1\}^2$. Quadratic and higher-order polynomial products are dealiased using the $2/3$-rule. Each system is solved numerically on a fine grid of at least twice the target spatial resolution ($N \ge 2M$) and downsampled to the stored grid via the spectral projection operator $\Pi_M$, which restricts the discrete Fourier transform to modes satisfying $|k_x|, |k_y| < M/2$ and rescales them by $(M/N)^2$.
        
        Initial conditions and heterogeneous media are generated as zero-mean, band-limited Gaussian random fields (GRFs) with uniform random phases:
        \begin{equation}
            \label{eq:app-grf}
            \hat{f}(k) = A(|k|)\bigl(\xi_1(k) + i\,\xi_2(k)\bigr), \quad \xi_{1,2} \sim \mathcal{N}(0,1)\ \text{i.i.d.}, \quad
            A(|k|) = e^{-(|k| - k_p)^2/2w^2}
        \end{equation}
        enforcing conjugate symmetry to guarantee real-valued fields in physical space, followed by normalisation to a specified root-mean-square (RMS) amplitude. The DNO benchmark substitutes the Gaussian profile $A(|k|)$ with an empirical directional JONSWAP wave spectrum. Channel data are stored in physical units and normalised during training using the channel-wise mean and standard deviation computed over the training partition.
    
    \paragraph{Checks}
        Every stored sample is verified against an independent \texttt{float64} numerical simulation. Worst-case metric values across each dataset are bounded by the thresholds specified in \cref{tab:checks}, while \cref{tab:measured} reports the empirical values obtained for checks C1--C5. Rollout benchmarks include the relative $L^2$ error between the stored sequence and a fresh re-integration as an additional diagnostic.
        
        \begin{table}[H]
            \centering
            \caption{Dataset validation checks. C1 and C3 bound the numerical error of the stored data, and C2 ensures that spatial projection retains the information the target depends on. C4 is stated relative to that error floor rather than in absolute terms.}
            \small
            \begin{tabular}{p{0.08\linewidth}p{0.60\linewidth}p{0.21\linewidth}}
                \toprule
                \textbf{check} & \textbf{definition} & \textbf{threshold} \\
                \midrule
                C1 & Relative $L^2$ difference between the stored target and a more precise simulation, refining each truncation parameter & $\le 10^{-4}$ \\
                C2 & $\lVert A - B\rVert_2/\lVert A\rVert_2$, where $A = \Pi_M S(u_{\mathrm{fine}})$, $B = \Pi_M S(\mathrm{Lift}(\Pi_M u_{\mathrm{fine}}))$, $S$ denotes fine-grid forward evolution over frames 11--20 from frame 10, and $\mathrm{Lift}$ denotes zero-padding to the fine grid & $\le 0.1 \times$ (mean-symbol baseline error) \\
                C3 & Fraction of fine-grid target energy discarded by the projection operator $\Pi_M$ onto the stored resolution (evaluated for static mappings) & $\le 10^{-6}$ \\
                C4 & Mean relative validation $L^2$ error of the mean-symbol baseline, measured against the numerical data floor $\max(\text{C1}, \text{C2})$ for rollouts and $\max(\text{C1}, \sqrt{\text{C3}})$ for static maps & $\ge 10 \times$ (numerical data floor) \\
                C5 & Validation split's median persistence null error across the target horizon & $\ge 0.2$ \\
                C6 & Benchmark-specific conservation laws and operator invariants & specific tolerances \\
                \bottomrule
            \end{tabular}
            
            \label{tab:checks}
        \end{table}

        \begin{table}[t]
        \caption{Empirical verification metrics representing the worst-case values measured on the released dataset. C1 is the largest error over all refinements and samples. C2 and C3 the largest over samples. C4 is the mean over the 200 validation samples and C5 is their median. For static maps (DNO, HYP), C3 substitutes for C2 and C5 does not apply. Every rollout error, C2 included, is the relative $L^2$ error over the full ten-frame target.}
        \centering
        \small
        \begin{tabular}{lllll}
            \toprule
            \textbf{benchmark} & \textbf{C1} & \textbf{C2 or C3} & \textbf{C4} & \textbf{C5} \\
            \midrule
            SQG & $1.6\times10^{-6}$  & $2.4\times10^{-10}$ & $0.914$  & $0.939$ \\
            KS  & $2.4\times10^{-5}$  & $7.9\times10^{-8}$  & $3.40$   & $1.09$ \\
            STF & $8.4\times10^{-5}$  & $2.2\times10^{-3}$  & $0.0269$ & $0.443$ \\
            VAW & $2.3\times10^{-6}$  & $2.3\times10^{-5}$  & $0.196$  & $1.55$ \\
            DNO & $1.4\times10^{-6}$  & $9.7\times10^{-7}$  & $0.166$  & --- \\
            HYP & $2.5\times10^{-14}$ & $1.5\times10^{-12}$ & $0.344$  & --- \\
            \bottomrule
        \end{tabular}
        
        \label{tab:measured}
    \end{table}

        Each benchmark defines two null baselines: projecting the final observed state forward identically for rollouts ($\hat{u}_{11:20} = u_{10}$), or zero for static residual operators ($\hat{y} = 0$); and replacing the true state- or medium-dependent symbol with a trivial multiplier, with free physical constants calibrated on the training split to minimize the loss.
        
    \paragraph{Surface quasi-geostrophic turbulence (SQG)}
        We simulate decaying, unforced two-dimensional surface quasi-geostrophic turbulence on $[0, 2\pi)^2$ \cite{held1995surface}:
        \begin{equation}
            \label{eq:app-sqg}
            \partial_t\theta + u \cdot \nabla\theta = -\nu(-\Delta)^4\theta, \qquad
            u = \nabla^{\perp}\psi = (-\partial_y\psi, \partial_x\psi), \qquad
            \hat{\psi}(k) = -|k|^{-1}\hat{\theta}(k), \quad \hat{\psi}(0) = 0 .
        \end{equation}
        The system is solved at $128^2$ and projected to $64^2$ via $\Pi_{64}$. The hyperviscous parameter $\nu = k_d^{1-2p} = 7.8125\times10^{-10}$ balances advective transport and dissipation at the dissipation scale $k_d = 20$ \cite{smith2002turbulent}, positioned immediately below the dealiased cutoff ($|k| < 42.7$). Initial conditions are GRF realizations from \cref{eq:app-grf} with $k_p = 6$, $w = 3$, band-limited to $|k| \le 16$ and scaled such that $\theta_{\mathrm{rms}} = u_{\mathrm{rms}} = 1$. Time stepping uses fourth-order integrating-factor Runge--Kutta (IF-RK4), which integrates dissipation exactly, with $\Delta t = 0.005$ (Courant number $1.2$). The first $t_{\mathrm{spin}} = 2.0$ is discarded to establish fully developed turbulent cascades, after which 20 frames are recorded at cadence $\tau = 0.5$ over $t \in [2.5, 12.0]$, spanning five active dyadic octaves.
        
        Refinement halves the time step ($\Delta t = 0.0025$) and refines the mesh to $256^2$ at the reduced step. The mean-symbol null is pure hyperdiffusion $\partial_t\theta = -\nu(-\Delta)^4\theta$ with advective terms set to zero; due to the small $\nu$, it closely approximates the persistence baseline. The solver satisfies the dissipation balance $\frac{d}{dt}\frac{1}{2}\lVert\theta\rVert_2^2 = -\nu\lVert(-\Delta)^2\theta\rVert_2^2$ across the temporal trajectory (relative error $\le 10^{-3}$) and conserves the quadratic invariants $\langle\theta^2\rangle$ and $\langle\theta, |k|^{-1}\theta\rangle$ under inviscid truncation over $t \in [0, 0.5]$ (error $\le 10^{-6}$).
    
    \paragraph{Shear-thinning flow (STF)}
        We consider decaying, unforced incompressible flow of a non-Newtonian Carreau--Yasuda fluid \cite{yasuda1981shear}, modifying standard Navier--Stokes dynamics with a generalized strain-rate-dependent viscosity:
        \begin{align}
            \label{eq:app-stf}
            \partial_t u + (u \cdot \nabla)u = \nabla\cdot\bigl(2\mu(\dot{\gamma})D(u)\bigr) - \nabla p, \\
            \nabla\cdot u = 0, \quad
            D(u) = \tfrac12(\nabla u + \nabla u^{\top}), \quad \dot{\gamma} = \sqrt{2D{:}D}, \notag
        \end{align}
        \begin{equation}
            \label{eq:app-carreau}
            \mu(\dot{\gamma}) = s\Bigl[\mu_{\infty} + (\mu_0 - \mu_{\infty})\bigl(1 + (\lambda\dot{\gamma})^a\bigr)^{(n-1)/a}\Bigr].
        \end{equation}
        The flow is solved at $256^2$ and projected to $64^2$ via $\Pi_{64}$. Its rheology uses power-law index $n = 0.4$ (matching physiological blood flow approximations, $0.357$ \cite{cho1991effects}), transition parameter $a = 2$, yielding the smooth dependence $(\lambda\dot{\gamma})^2 = 2\lambda^2 D{:}D$, zero-shear viscosity $\mu_0 = 1$, infinite-shear ratio $\mu_{\infty}/\mu_0 = 0.02$, relaxation time $\lambda = 1$ and scaling factor $s = 0.025$. These place the flow at a large-scale Reynolds number $\mathrm{Re} \approx 20$, with viscous-to-advective stress ratio $0.27$--$0.34$ and non-dimensional strain rate $\lambda\dot{\gamma}$ ranging from $0.41$ (p1) to $13.3$ (p99), $83\%$ of spatial points satisfying $\lambda\dot{\gamma} > 2$, and dynamic range $\mu/\mu_0 \in [0.23, 0.96]$ across five active octaves. The initial condition is a divergence-free velocity derived from a stream function GRF (\cref{eq:app-grf}) with $k_p = 6$, $w = 2$, $|k| \le 12$, normalized to RMS velocity $1$. Time stepping applies the solenoidal Leray projection and IF-RK4 integrating the reference linear diffusion $-\mu_r|k|^2$ with $\mu_r = s\mu_0/2$, leaving the residual viscous stress $2(\mu - \mu_r)D$ explicit ($\mu \le s\mu_0 = 2\mu_r$), with $\Delta t = 0.002$. Twenty frames are recorded at temporal step $\tau = 0.05$ across $t \in (0, 1.0]$; zero spin-up is required, as initial fields are solenoidal and dynamically admissible at $t = 0$.
        
        Refinement halves the time step ($\Delta t = 0.001$) and refines the mesh to $512^2$. The mean-symbol null is the equivalent Newtonian flow with globally calibrated viscosity $\bar{\mu} \approx 0.34\,s\mu_0$ (error $0.027$). The solver enforces the incompressibility constraint $\lVert\nabla\cdot u\rVert_2/\lVert\nabla u\rVert_2 \le 10^{-12}$ and satisfies the kinetic energy dissipation identity $\frac{d}{dt}\frac{1}{2}\lVert u\rVert_2^2 = -\langle 2\mu D{:}D\rangle$ per recording step (relative error $\le 10^{-6}$).
    
    \paragraph{Viscoacoustic waves (VAW)}    
        We solve the decoupled constant-$Q$ viscoacoustic wave formulation of \cite{zhu2014modeling}, incorporating Kjartansson rheology through spatial fractional Laplacians:
        \begin{equation}
            \label{eq:app-vaw}
            \partial_{tt}p = c(x)^2\Bigl[\eta(x)(-\Delta)^{\gamma(x)+1}p + \tau(x)\,\partial_t(-\Delta)^{\gamma(x)+1/2}p\Bigr],
        \end{equation}
        \begin{align*}
            \label{eq:app-vaw-coefficients}
            \gamma = \frac{\arctan(1/Q)}{\pi}, \quad
            \eta = -c_0^{2\gamma}\omega_0^{-2\gamma}\cos(\pi\gamma), \\
            \tau = -c_0^{2\gamma-1}\omega_0^{-2\gamma}\sin(\pi\gamma), \quad
            c = c_0\cos(\pi\gamma/2),
        \end{align*}
        where $c_0(x)$ is the acoustic phase velocity at reference frequency $\omega_0$. In the lossless limit $Q \to \infty$, $\gamma \to 0$ and the system recovers the classical acoustic wave equation $\partial_{tt}p = c_0^2\Delta p$. The spatially varying fractional Laplacian is evaluated by expanding around the logarithmic mean attenuation $\bar{Q} = \sqrt{Q_{\min}Q_{\max}} \approx 31$ \cite{zhang2026fourier}: $|k|^{2s(x)} = |k|^{2\bar{s}}\sum_{m=0}^{M}\frac{\bigl(2(s(x) - \bar{s})\ln|k|\bigr)^m}{m!}$, decoupling the operator into $M+1$ invariant Fourier multipliers modulated by local powers of $(s(x) - \bar{s})$.
        
        The wavefield is solved at $128^2$ and projected to $64^2$ via $\Pi_{64}$. The medium is $c_0(x) = 1 + 0.25\,g(x)$ with GRF $g$ (\cref{eq:app-grf}, $k_p = 2$, $w = 3$, $|k| \le 6$, unit peak), and an attenuation profile $\log Q(x)$ generated independently and mapped to $[\log 8, \log 120]$; both profiles are band-limited below the $2/3$-dealiasing cutoff. The expansion uses reference frequency $\omega_0 = 8$ and truncation order $M = 4$, for which the exponent $2 + 2\gamma(x)$ varies smoothly from $2.005$ ($Q = 120$) to $2.079$ ($Q = 8$) and the fifth-order truncation term at $Q = 8$, $|k| = 16$ is bounded by $9.5\times10^{-7}$. The source is an initial pressure pulse from \cref{eq:app-grf} ($k_p = 6$, $w = 2$, $3 \le |k| \le 10$, RMS amplitude $1$) released from rest ($\partial_t p|_{t=0} = 0$), integrated by explicit fourth-order Runge--Kutta (RK4) in first-order state-space form $(p, \partial_t p)$ with $\Delta t = 0.01$ (Courant number $0.25$) and dealiased spatial products with the medium coefficients. Twenty frames are recorded at sampling period $\tau = 0.06$ spanning $t \in (0, 1.2]$.
        
        Refinement halves the time step ($\Delta t = 0.005$), raises the expansion order $M: 4 \to 6$, and refines the mesh to $256^2$. The mean-symbol null is a homogeneous background medium with $c_0 \equiv \bar{c}_0$ and $Q \equiv \exp(\overline{\log Q})$ (error $0.196$); component ablation yields homogeneous velocity $c_0$ with true $Q(x)$ ($0.195$), lossless propagation $Q \to \infty$ ($0.053$), spatially constant fractional order $\bar{\gamma}$ ($0.023$), and spatially uniform attenuation $\bar{Q}$ ($0.020$). Setting $Q = 10^8$ recovers the lossless acoustic operator asymptotically (discrepancy $2.6\times10^{-9}$), and in homogeneous media the modal invariants $\frac{1}{2}|\widehat{\partial_t p}|^2 + \frac{1}{2}c^2|\eta|\,|k|^{2\gamma+2}|\hat{p}|^2$ decay monotonically, verified across $Q \in \{8, 31, 120\}$.
    
    \paragraph{Dirichlet--Neumann operator (DNO)}    
        For free-surface elevation $\eta(x)$ and surface velocity potential $\psi(x) = \phi(x, \eta(x))$ over an infinitely deep fluid layer, the Dirichlet--Neumann operator $G(\eta)\psi$ maps Dirichlet boundary data to the scaled outward normal derivative at the boundary:
        \begin{equation}
            G(\eta)\psi = \left.\left(\partial_z \phi - \nabla_x\eta \cdot \nabla_x\phi\right)\right|_{z=\eta(x)} = \sqrt{1 + |\nabla\eta|^2}\,\partial_n\phi\bigr|_{z=\eta(x)} .
        \end{equation}
        This represents the non-local mapping of Zakharov's Hamiltonian water-wave equations \cite{zakharov1968stability}. The target prediction is isolated to the non-linear perturbation away from the flat-surface operator $G(\eta)\psi - |D|\psi$, with $|D| = (-\Delta)^{1/2} = G(0)$, as the flat-surface multiplier $|D|$ dominates the magnitude and is reproduced identically by standard spectral layers.
        
        The forward operator is computed via the High-Order Spectral (HOS) perturbation expansion \cite{Dommermuth1987high}, expanding the vertical surface velocity $W(x) = \partial_z\phi|_{z=\eta}$ into a Taylor series about $z = 0$, yielding $G(\eta)\psi = W(1 + |\nabla\eta|^2) - \nabla\eta\cdot\nabla\psi$.
        
        Surfaces are drawn from a directional JONSWAP spectrum \cite{hasselman1973jonswap} with peak enhancement $\gamma = 3.3$, spectral widths $\sigma_a = 0.07$, $\sigma_b = 0.09$, peak wavenumber $k_p = 4$, truncated to $1 \le |k| \le 3k_p$; directional spreading follows $\cos^2(\pi\theta/2\beta)$ for $|\theta| \le \beta = \pi/4$ along the $+x$ axis, wave steepness is $k_p\eta_{\mathrm{rms}} \sim U[0.04, 0.07]$, and the linear surface potential is $\hat{\psi}(k) = -i\,\operatorname{sgn}(k_x)\sqrt{g/|k|}\,\hat{\eta}(k)$ with $g = 1$. Each realization is then integrated for 10 peak wave periods ($T_p = 2\pi/\sqrt{gk_p}$) under Zakharov Hamiltonian dynamics at HOS order 5 on a $128^2$ grid, via RK4 with $\Delta t = T_p/126$; non-linear terms are smoothly ramped by $1 - \exp[-(t/5T_p)^4]$ and fields are filtered to $|k| \le 16$ between steps, establishing bound harmonics (skewness shifts from $0.148$ at $t = 1.3T_p$ to $0.205$ at $t = 10T_p$). The target is finally computed at HOS expansion order 14 on a $256^2$ grid from the zero-padded spin-up states and downsampled to $64^2$ via $\Pi_{64}$. Realizations are rejected and redrawn (up to 12 attempts) if the relative difference against order 16 exceeds $10^{-5}$, the truncation tail energy exceeds $10^{-6}$, or the self-adjointness defect exceeds $10^{-6}$, and steepness is capped at $0.07$ to prevent perturbation breakdown \cite{nicholls2001stability}.
        
        Refinement raises the expansion order $14 \to 16$ ($\le 10^{-5}$) and the grid to $512^2$ ($\le 10^{-6}$). The mean-symbol null is the first-order Craig--Sulem bilinear correction $G_1(\eta)\psi = -\nabla\cdot(\eta\nabla\psi) - |D|(\eta|D|\psi)$ \cite{Craig1993NumericalSO}, corresponding to the leading-order non-linear term (residual error $0.13$ ($0.11-0.17$) below $0.045$; $0.20$ ($0.16-0.25$) above $0.065$; mean $0.166$); the trivial baseline is zero. The evaluated operator preserves the flat-surface properties $G(\eta)1 = 0$ and $G(0)\psi = |D|\psi$ (errors $\le 10^{-14}$) and remains self-adjoint, $\lvert\langle G(\eta)\psi_1, \psi_2\rangle - \langle\psi_1, G(\eta)\psi_2\rangle\rvert \le 4.8\times10^{-7}$ across band-limited test functions (gated at $10^{-6}$), an identity independent of every truncation in the expansion.
    
    \paragraph{Hyperelasticity (HYP)}    
        We consider an incompressible thin Ogden rubber sheet under plane-stress deformation, where the principal stretch outside the plane is kinematically strained via incompressibility $\lambda_3 = (\lambda_1\lambda_2)^{-1}$. The static mapping evaluates the internal force divergence:
        \begin{align}
            \label{eq:app-hyp}
            \mathrm{target} = \operatorname{Div}P(F), \quad F = I + \nabla u, \quad P = \frac{\partial W}{\partial F}, \\
            W(\lambda_1, \lambda_2) = \sum_{p=1}^{3}\frac{\mu_p}{\alpha_p}\Bigl(\lambda_1^{\alpha_p} + \lambda_2^{\alpha_p} + (\lambda_1\lambda_2)^{-\alpha_p} - 3\Bigr),
        \end{align}
        which represents the momentum balance residual computed at each step of an implicit non-linear solver. Material parameters match Ogden's empirical fit to Treloar's experimental data \cite{ogden1972large}: $\alpha = (1.3, 5.0, -2.0)$ and $\mu = (1.0, 0.0019048, -0.015873)$ (normalized to $\mu_1 = 1$), yielding an infinitesimal shear modulus $\mu_0 = \frac{1}{2}\sum_p\mu_p\alpha_p = 0.671$.
        
        In-plane singular values $\lambda_1 \ge \lambda_2$ are extracted via an exact $2\times 2$ singular value decomposition $F = U\Sigma V^{\top}$, yielding the first Piola--Kirchhoff stress tensor $P = U\operatorname{diag}(\partial W/\partial\lambda_1, \partial W/\partial\lambda_2)V^{\top}$ \cite{ogden1997non}. Spatial divergence $\operatorname{Div}$ is evaluated spectrally, avoiding finite-difference discretization errors. The material satisfies strong ellipticity across $\lambda \in [0.01, 100]$. The formulation assumes the sheet remains planar under tension; out-of-plane compressive buckling is constrained.
        
        The operator is evaluated at $512^2$ and projected to $128^2$ via $\Pi_{128}$; truncation to $64^2$ instead yields an energy tail of $3.0\times10^{-6}$, violating check C3. Displacement components are drawn independently from \cref{eq:app-grf} ($k_p = 3$, $w = 1$, $1 \le |k| \le 6$), providing three input octaves and generating 3--5 active octaves in the stress divergence target, and are rescaled per sample via root-finding such that the RMS stretch metric $\sqrt{\langle(\lambda_1-1)^2 + (\lambda_2-1)^2\rangle}$ matches a random draw $U[0.10, 0.25]$. Samples violating $\min_{x}\lambda_2(x) \ge 0.36$ are rejected and redrawn (up to 200 attempts) to match the valid empirical strain range of Treloar's experimental data, where maximum uniaxial tension reaches $0.36 = 7.6^{-\frac{1}{2}}$.
        
        Refinement doubles the spatial grid to $1{,}024^2$ ($\le 10^{-13}$). The mean-symbol null is linear isotropic elasticity $L(u) = \mu_L\Delta u + (\lambda_L + \mu_L)\nabla(\nabla\cdot u)$, fitted across the training partition via least squares (relative error $0.22$ at strain amplitude $0.10$, and $0.50$ at amplitude $0.25$); the trivial baseline is zero. The stress evaluation is verified against the closed-form neo-Hookean tensor $P = F - J^{-2}F^{-\top}$ under $\alpha = 2$, $\mu = 1$ ($2.5\times10^{-15}$), which shares no decomposition with the solver, and recovers linear elasticity in the infinitesimal limit ($\times 10^{-4}$ amplitude), giving $(\mu_L, \lambda_L + \mu_L) = (0.673, 2.03)$ against the theoretical $(0.671, 2.013)$; the acoustic tensor remains pointwise positive definite (minimum eigenvalue $\ge 0.53$).
    
    \paragraph{Kuramoto--Sivashinsky, 2-D (KS)}   
        We solve the isotropic, two-dimensional Kuramoto--Sivashinsky equation on $[0, 16\pi)^2$ \cite{kuramoto1976ks, sivashinsky1977hydro}:
        \begin{equation}
            \label{eq:app-ks}
            \partial_t u + \Delta u + \Delta^2 u + \tfrac12|\nabla u|^2 = 0 .
        \end{equation}
        The rotationally invariant biharmonic operator $\Delta^2$ is employed in place of directional derivatives ($\partial_x^4 + \partial_y^4$) to preserve continuous rotational symmetry. The non-linear advection term drives a spatial mean drift according to $\frac{d}{dt}\bar{u} = -\frac{1}{2}\langle|\nabla u|^2\rangle$, but this uniform shift decouples from the spatial gradients, so the spatial mean is projected out at each time step and stored as zero.
        
        The domain has fundamental wavenumber $k_{\min} = 1/8$, yielding $\approx 200$ linearly unstable Fourier modes, and its parameter $(2\pi/L)^2 = 0.016$ lies well within the fully developed chaotic regime ($< 0.1$ \cite{Kalogirou2015ks}). The equation is solved at $128^2$ and downsampled to $64^2$ via $\Pi_{64}$, using fourth-order Exponential Time Differencing Runge--Kutta (ETDRK4) \cite{kassam2005fourth} on the stiff linear operator $|k|^2 - |k|^4$ with 32-point complex contour integration and $\Delta t = 0.0125$, the non-linear gradient products being dealiased via the $2/3$-rule; the field is projected to real space at every step to prevent exponential round-off amplification along the maximum linear growth rate ($1/4$). Initial conditions are GRF realizations from \cref{eq:app-grf} restricted to $|k| \le 1$ with RMS amplitude $10^{-2}$, integrated for $t_{\mathrm{spin}} = 300$ and discarded, attractor dynamics stabilizing by $t \approx 40$. Twenty frames are then recorded at sampling period $\tau = 1.0$ across four active dyadic octaves, with trajectory divergence displaying a Lyapunov $e$-folding time of $4.5$ ($2.2$ $e$-folds across the target horizon).
        
        Refinement halves the time step ($\Delta t = 0.00625$) and refines the grid to $256^2$. The mean-symbol null is the decoupled linear evolution $\partial_t u = -\Delta u - \Delta^2 u$. Isolated infinitesimal Fourier modes grow at the rates predicted by the linear dispersion $|k|^2 - |k|^4$ (relative error $\le 10^{-6}$), and attractor stationarity is confirmed by matching the sample medians of $\langle u^2 \rangle$ across subsequent 20-frame windows to within $5\%$.

\begin{figure}[H]
    \centering
    \caption{ Error maps on \ourbench for all baselines}
    \includegraphics[width=.6\textwidth]{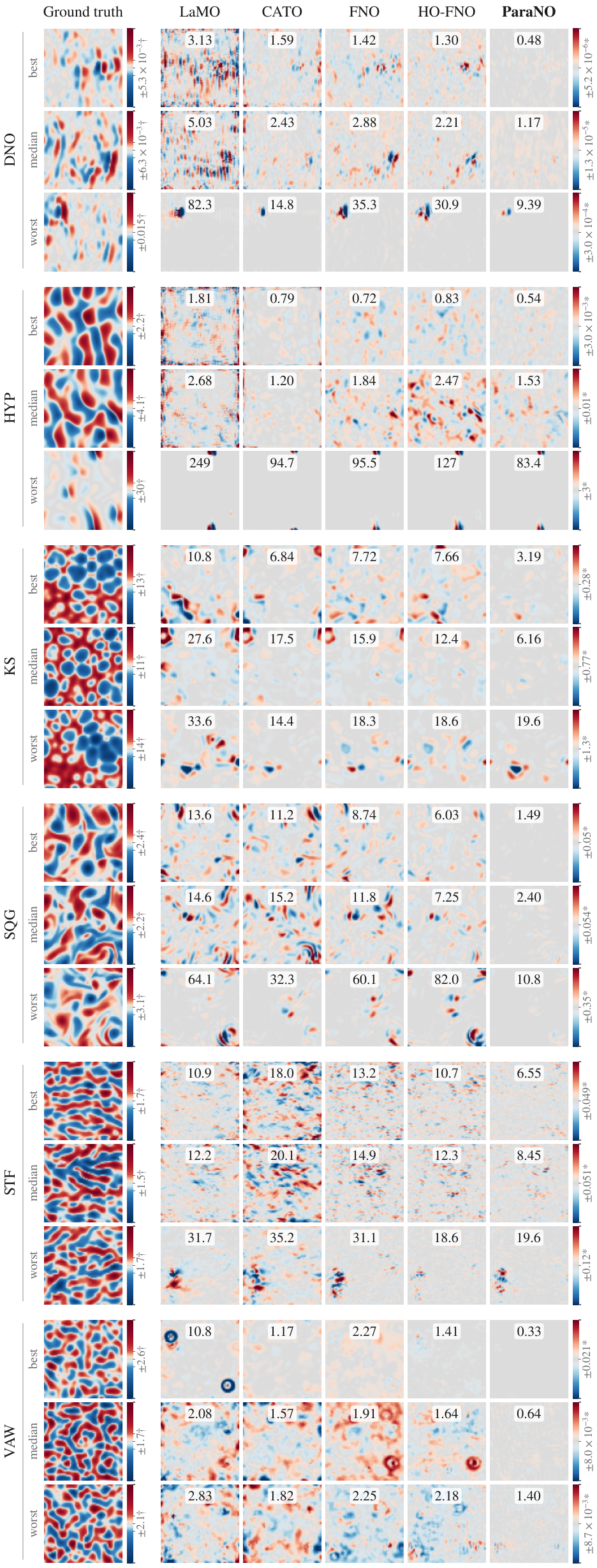}
    \label{fig:nl6-all-errors}
    \end{figure}

    \paragraph{Error Maps for All Baselines.} We further show the error maps for all baselines evaluated on \ourbench, extending the results of \cref{fig:median-errors} to the worst and best test samples, ranked by \our's error
    (\cref{fig:nl6-all-errors}).

\vspace{-1.5mm}
\subsection{Zero-shot resolution transfer}
\label{app:res-transfer}
\begin{figure}[H]
    \includegraphics[width=\textwidth]{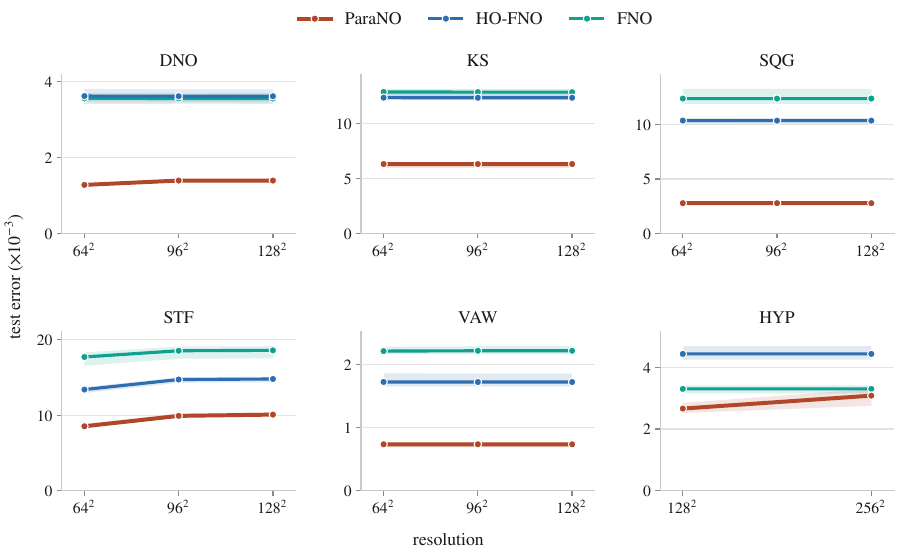}
    \caption{ Trained checkpoints at the base resolution (the first x-axis entry), evaluated on higher resolutions without any retraining.\vspace{-3mm}}
    \label{fig:res-transfer}
\end{figure}

\vspace{-1.5mm}
One of the characteristic components of NOs is their function to function learning capabilities. Thus, some operators can effectively train at one resolution and evaluate at another without dropping accuracy, and so are discretisation-invariant. We show empirically in \cref{fig:res-transfer} that \our's loss, like that of FNO and HO-FNO, stays mostly flat when transferring to higher resolutions.

 \vspace{-1.5mm}
\subsection{Spectral error analysis}
    \label{app:spectra}
\vspace{-1.5mm}
We compare \our with every baseline frequency by frequency, using the seed-42 runs of \cref{tab:paradiff-results} (LaMO, CATO, FNO and HO-FNO, the baselines that ran on every benchmark). Every figure shares one layout. The top row plots each model's power spectrum against the ground truth's, averaged across every test sample. The bottom row plots each model's relative error at every radial frequency $k$, $\bigl(\sum_n \|\widehat{e}_n\|_k^2 / \sum_n \|\widehat{u}_n\|_k^2\bigr)^{1/2}$, where $\|\cdot\|_k$ is the norm over the Fourier modes with $|\xi| \approx k$, on a logarithmic and on a linear axis. Every panel covers every frequency of the grid, out to the corners of the Fourier box, and the vertical line marks the Nyquist radius. Where the truth holds almost no power, at the zero frequency of a zero-mean field and in the tail of a smooth one, the relative error reaches several orders of magnitude and dominates the linear axis.
\clearpage


\begin{figure}[H]
    \centering
    \includegraphics[width=\textwidth]{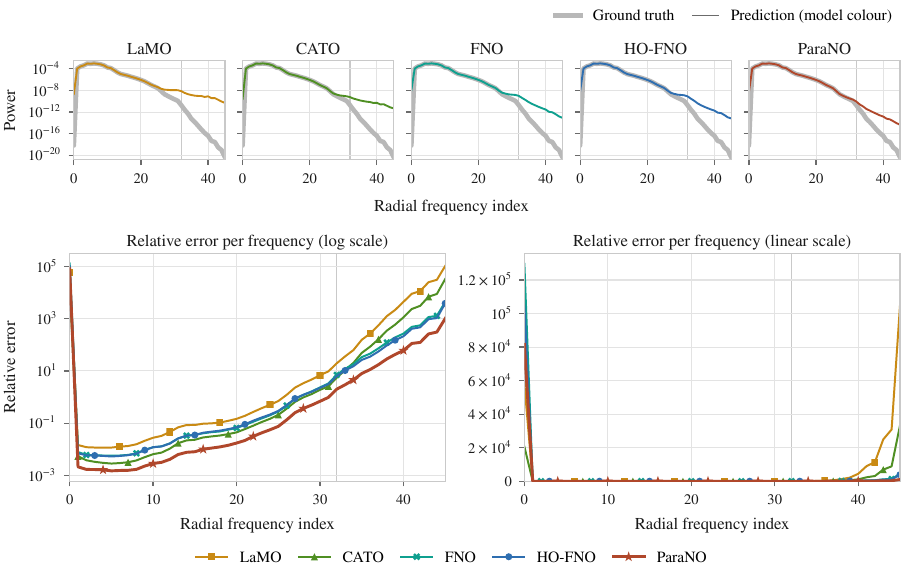}
    \caption{ Dirichlet--Neumann spectra. \our follows the true spectrum up to the Nyquist radius, while every baseline deviates from index 26 to 29. \our's error is the lowest at every frequency, and its lead over the best baseline, CATO, grows from $1.8\times$ at the lowest frequencies to $2.7\times$ near the Nyquist radius.\vspace{-4mm}}
    \label{fig:spectrum-dno}
\end{figure}

\begin{figure}[H]
    \centering
    \includegraphics[width=\textwidth]{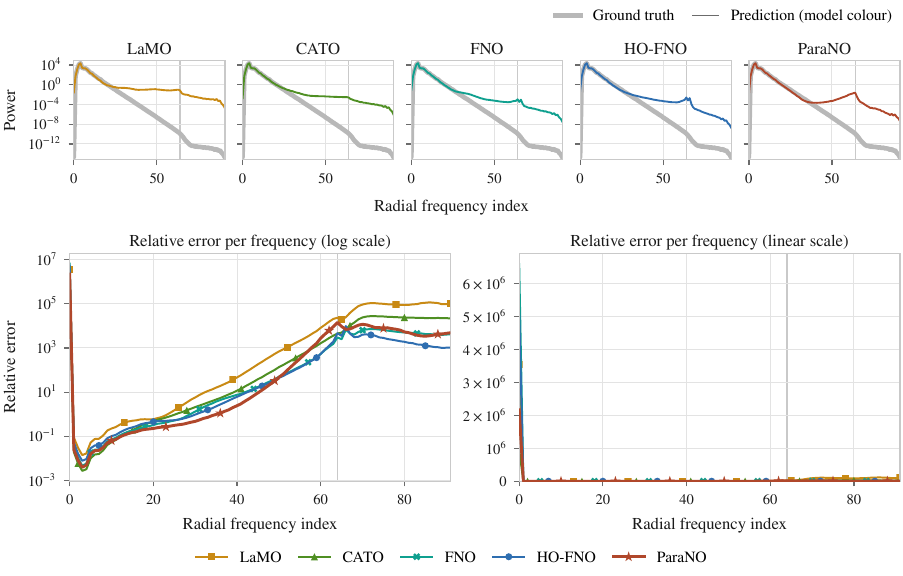}
    \caption{ Hyperelasticity spectra. CATO has the lowest error up to index 12, \our from 13 to 49, and HO-FNO at most frequencies above that; \our's energy peaks at the Nyquist radius.\vspace{-3mm}}
    \label{fig:spectrum-hyp}
\end{figure}

\begin{figure}[H]
    \centering
    \includegraphics[width=\textwidth]{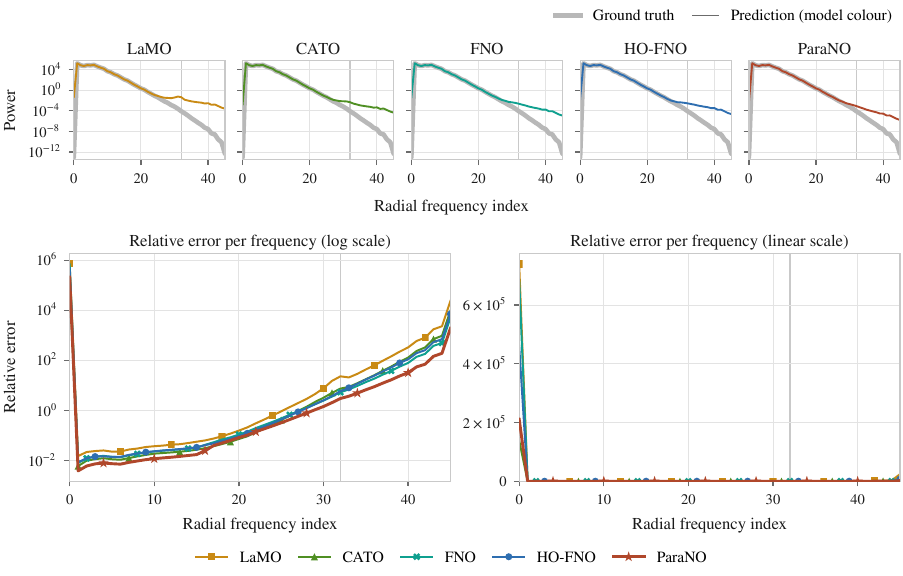}
    \caption{ Kuramoto--Sivashinsky spectra. \our's error is the lowest at every frequency, except indices 17 to 22, where CATO's is; it is $1.5\times$ below the best baseline's, CATO's, at the lowest frequencies and $1.2\times$ below it near the Nyquist radius.}
    \label{fig:spectrum-ks}
\end{figure}

\begin{figure}[H]
    \centering
    \includegraphics[width=\textwidth]{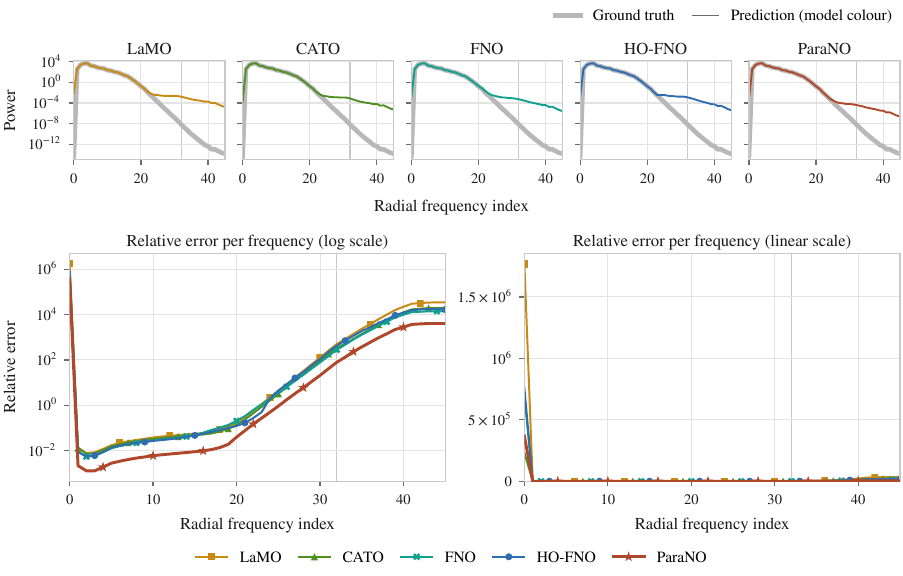}
    \caption{ Surface quasi-geostrophic spectra. \our's error is the lowest at every frequency, $4.6\times$ below the best baseline's, FNO's, at the lowest frequencies and $3.5\times$ below CATO's, the best near the Nyquist radius.}
    \label{fig:spectrum-sqg}
\end{figure}

\begin{figure}[H]
    \centering
    \includegraphics[width=\textwidth]{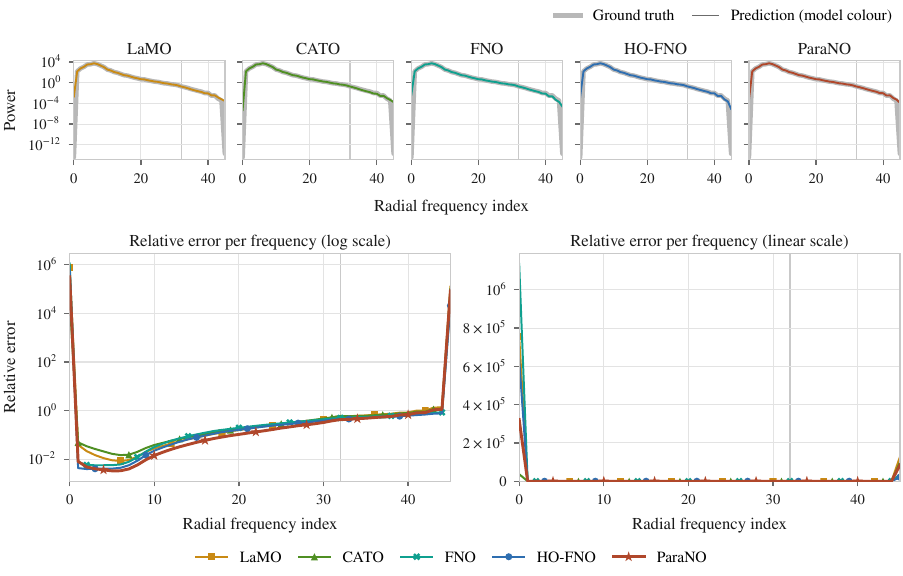}
    \caption{ Shear-thinning flow spectra. Every model follows the true spectrum until its sharp drop at the last corner frequencies, where every error jumps by several orders of magnitude.}
    \label{fig:spectrum-stf}
\end{figure}

\begin{figure}[H]
    \centering
    \includegraphics[width=\textwidth]{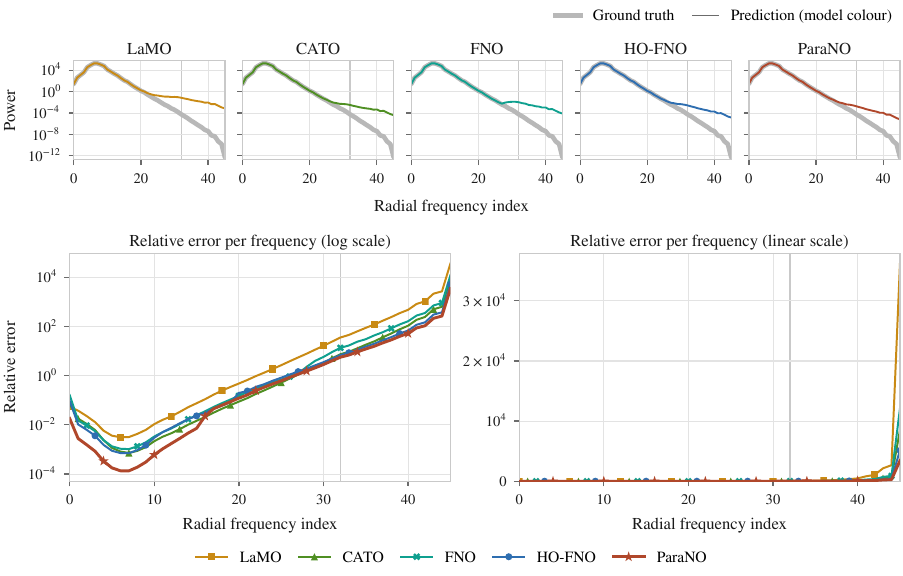}
    \caption{Viscoacoustic spectra. Where the true spectrum decays, every model's spectrum leaves it between indices 23 and 28, \our's at 27. \our's error is the lowest up to index 15, $4.8\times$ below the best baseline's, HO-FNO's, at the lowest frequencies; CATO's is the lowest from 16 to 27.}
    \label{fig:spectrum-vaw}
\end{figure}

\begin{figure}[H]
    \centering
    \includegraphics[width=\textwidth]{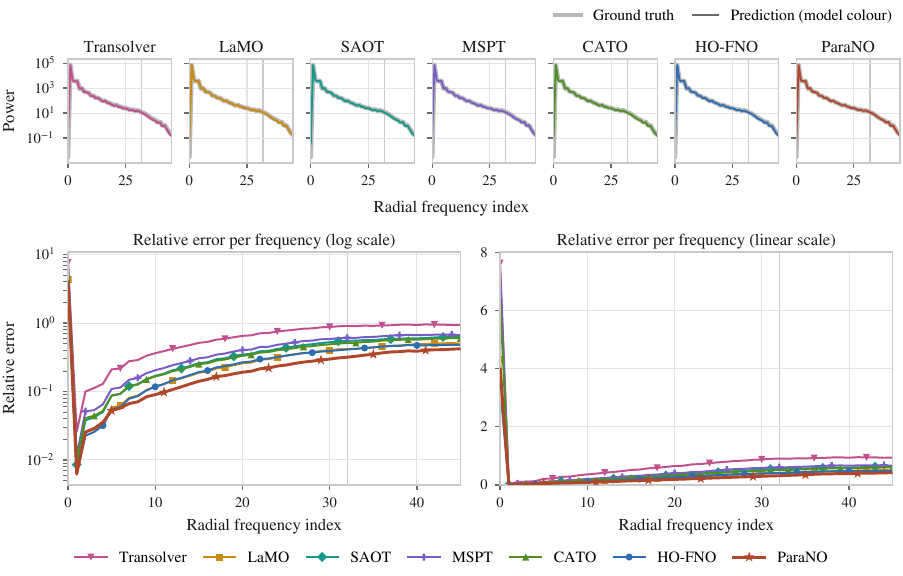}
    \caption{ Navier--Stokes spectra. Every model follows the true spectrum over the whole range. \our's error is the lowest from index 5 upwards, and its lead widens by the highest frequencies: 0.24 against LaMO's 0.33 between index 20 and the Nyquist radius.}
    \label{fig:spectrum-ns}
\end{figure}

\end{document}